\documentclass[10pt,a4paper]{article}
\usepackage[T1]{fontenc}
\usepackage{mathpazo}
\usepackage[scaled=0.94]{helvet}
\usepackage[left=74.41bp,right=74.41bp,top=65.2bp,bottom=65.2bp,headheight=21bp,headsep=22.31bp,footskip=19.1bp]{geometry}
\usepackage{microtype,amsmath,amsthm,booktabs,multirow}
\usepackage{graphicx,xcolor,fancyhdr,caption,titlesec,wrapfig}
\usepackage{marvosym}
\usepackage[authoryear,round]{natbib}
\usepackage{tikz}
\definecolor{ink}{HTML}{172536}
\definecolor{heading}{HTML}{294D73}
\definecolor{muted}{HTML}{637181}
\definecolor{rulegray}{HTML}{CDD4DC}
\definecolor{titlefill}{HTML}{F1F3F6}
\definecolor{accent}{HTML}{436880}
\definecolor{light}{HTML}{EDF4FB}
\definecolor{lavender}{HTML}{F0ECF8}
\definecolor{sage}{HTML}{ECF4EC}
\definecolor{cream}{HTML}{FCF4E3}
\newcommand{\papertitle}{FlashCodeReview: Efficient Agentic Code Review with Breadth-First Reasoning}
\newcommand{\paperdate}{December 28, 2026}
\graphicspath{{assets/}}
\newcommand{\paperauthors}{%
  \parbox{\linewidth}{%
    \raggedright
    Xuning~He\textsuperscript{1}\quad
    Zibin~Feng\textsuperscript{1}\quad
    Qingyuan~Shi\textsuperscript{1}\quad
    Anping~Su\textsuperscript{1}\quad
    Binghuan~Wang\textsuperscript{1}\quad
    Yu~Wu\textsuperscript{1}\\[3bp]
    Xue~Jiang\textsuperscript{2,3}\quad
    Yihong~Dong\textsuperscript{1,\Letter}%
  }%
}
\newcommand{\paperaffiliations}{%
  \textsuperscript{1}Shanghai Jiao Tong University\hspace{13bp}%
  \textsuperscript{2}Peking University\hspace{13bp}%
  \textsuperscript{3}Shanghai Qi Zhi Institute}
\usepackage[colorlinks=true,linkcolor=heading,citecolor=heading,urlcolor=ink,pdftitle={\papertitle},pdfsubject={Research draft}]{hyperref}
\hypersetup{pdfauthor={Xuning He, Zibin Feng, Qingyuan Shi, Anping Su, Binghuan Wang, Yu Wu, Xue Jiang, Yihong Dong}}
\theoremstyle{definition}
\newtheorem{lemma}{Lemma}
\newcommand{\pagenumber}{\color{muted}\fontsize{8.5bp}{10bp}\selectfont\thepage}
\renewcommand{\headrule}{\hbox to\headwidth{\color{rulegray}\leaders\hrule height .4bp\hfill}}
\fancypagestyle{appendixcontents}{\fancyfoot{}}
\fancypagestyle{first}{\fancyhf{}\fancyfoot[C]{\pagenumber}\renewcommand{\headrule}{}}
\titleformat{\section}{\sffamily\bfseries\color{heading}\fontsize{11.9bp}{14bp}\selectfont}{\thesection}{0.55em}{}
\titleformat{\subsection}{\sffamily\bfseries\color{heading}\fontsize{10bp}{12bp}\selectfont}{\thesubsection}{0.55em}{}
\titleformat{\paragraph}[runin]{\bfseries\normalsize}{}{0pt}{}
\titlespacing*{\section}{0pt}{17bp plus 2bp minus 1bp}{9bp}
\titlespacing*{\subsection}{0pt}{13bp plus 2bp minus 1bp}{6.5bp}
\titlespacing*{\paragraph}{0pt}{6bp}{0.55em}
\DeclareCaptionFont{referencebody}{\rmfamily\fontsize{9bp}{11.3bp}\selectfont}
\DeclareCaptionFont{referencelabel}{\sffamily\bfseries\fontsize{9bp}{11.3bp}\selectfont}
\newcommand{\commit}[1]{\texttt{#1}}
\newsavebox{\titlecard}
\newlength{\cardpadding}
\ifdefined\pdfminorversion
\fi

\makeatletter
\newcommand{\printappendixcontents}{%
  \clearpage
  \thispagestyle{appendixcontents}%
  \begingroup
  \color{heading}%
  \hypersetup{linktoc=all,linkcolor=heading}%
  \pdfbookmark[0]{Appendix}{appendix-contents}%
  \section*{Appendix}%
  \vspace{12bp}%
  \setcounter{tocdepth}{2}%
  \renewcommand{\@dotsep}{6.5}%
  \renewcommand*{\l@subsection}{\@dottedtocline{2}{1.8em}{2.75em}}%
  \@starttoc{apc}%
  \endgroup
  \clearpage
}

\newcommand{\startpaperappendices}{%
  \def\hyper@link##1##2##3{##3}%
  \renewcommand{\ttdefault}{\rmdefault}%
  \urlstyle{same}%
  \appendix
  \counterwithin{table}{section}%
  \counterwithin{equation}{section}%
  \let\paper@addcontentsline\addcontentsline
  \renewcommand{\addcontentsline}[3]{%
    \paper@addcontentsline{##1}{##2}{##3}%
    \def\paper@entryext{##1}%
    \def\paper@tocfile{toc}%
    \ifx\paper@entryext\paper@tocfile
      \addtocontents{apc}{\protect\contentsline{##2}{##3}{\thepage}{\@currentHref}}%
    \fi
  }%
}
\makeatother

\begin{document}
\ifdefined\pdfminorversion\else
  
\fi

\newgeometry{left=74.41bp,right=74.41bp,top=41bp,bottom=55bp,headheight=21bp,headsep=22.31bp,footskip=19.1bp}
\color{ink}
\thispagestyle{first}
\noindent\vbox to 24.35bp{\vfill
\hbox to\linewidth{\includegraphics[width=70.88bp]{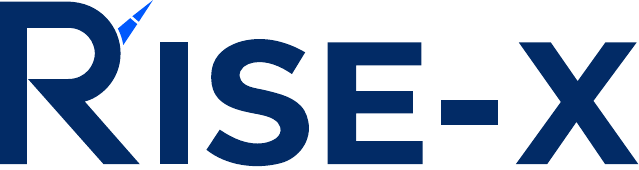}\hfill\sffamily\color{muted}\fontsize{10bp}{12bp}\selectfont\paperdate}
\kern3.56bp
{\color{rulegray}\hrule height 0.55bp width\linewidth}\kern0pt}\par\nointerlineskip
\vspace{10bp}
\sbox{\titlecard}{\begin{minipage}{\dimexpr\linewidth-2\cardpadding\relax}
\setlength{\parskip}{0pt}
{\sffamily\bfseries\color{ink}\fontsize{16bp}{27bp}\selectfont
\hspace*{-1.98bp}\raisebox{-5.15bp}[0pt][0pt]{%
  \includegraphics[width=28.8bp]{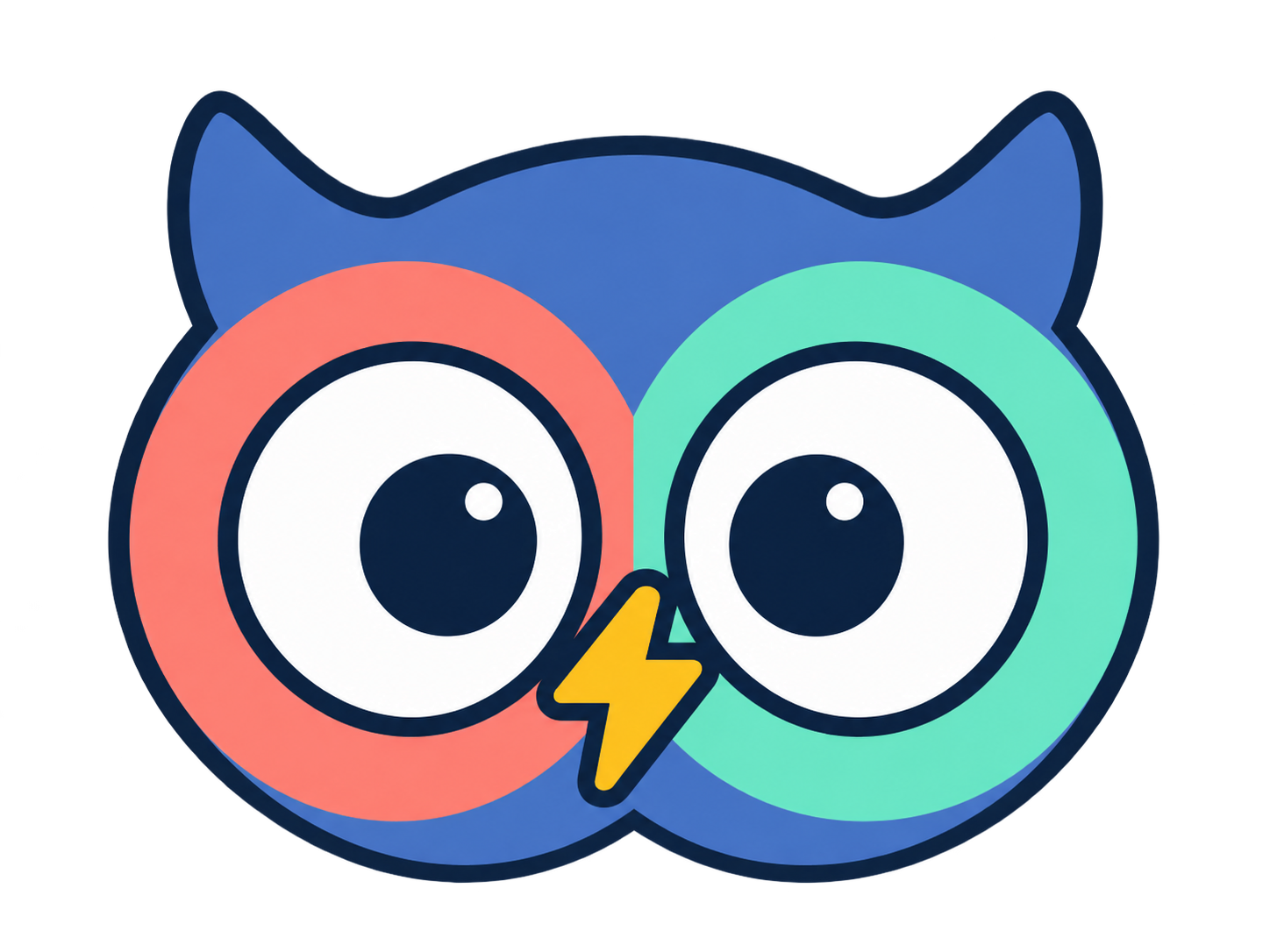}}\hspace{3.35bp}%
FlashCodeReview: Efficient Agentic Code Review \\ with Breadth-First Reasoning\par}
\ifx\paperauthors\empty
\else
\vspace{10bp}
{\sffamily\bfseries\color{black}\fontsize{9.6bp}{13bp}\selectfont
  \noindent\hbox to\linewidth{\paperauthors}\par}
\vspace{4bp}
{\sffamily\bfseries\color{heading}\fontsize{9bp}{12bp}\selectfont
  \noindent\paperaffiliations\par}
\fi
\vspace{10bp}
{\sffamily\bfseries\color{heading}\fontsize{8bp}{10bp}\selectfont ABSTRACT\par}
\vspace{6bp}
\fontsize{10bp}{12.8bp}\selectfont\setlength{\baselineskip}{12.8bp}\color{black}
Code review is essential for ensuring software quality, which yet usually incurs substantial token consumption and time overhead. Most code review agents follow the paradigm of depth-first reasoning commonly adopted in code generation, where code is constructed incrementally through successive generation steps. However, code review operates on fixed code changes, requiring agents to gather and examine evidence across relevant code and dependencies in a breadth-first manner. 
To this end,we introduce \textbf{FlashCodeReview, an efficient code review system built on breadth-first reasoning}.
For each group of functionally related changes, FlashCodeReview brings together the changes and their relevant dependencies in a shared context before reasoning begins.
The General Agent and Scenario Agent independently examine this evidence in parallel from complementary perspectives.
The former checks for implementation errors, while the latter compares the old and new code under the same scenario to identify regressions.
Only when the initial evidence is insufficient do agents request further evidence through parallel retrieval.
PR-level synthesis verifies findings against code and merges comments about the same root cause.
Across multiple code review benchmarks, FlashCodeReview achieves higher F1 scores than the evaluated state-of-the-art methods.
Compared with a state-of-the-art baseline, it achieves a \textbf{7.3\(\times\) speedup} and uses \textbf{97.1\% fewer tokens} per pull request.
These results show that FlashCodeReview's insight of gathering code evidence up front reduces the cost of pull request review, offering a new design direction for efficient code review.
\par\vspace{10.5bp}
{\sffamily\fontsize{9bp}{13bp}\selectfont
\textbf{GitHub Repo:}\hspace{4bp}\href{https://github.com/RISE-X-Lab/FlashCodeReview}{\textcolor{heading}{https://github.com/RISE-X-Lab/FlashCodeReview}}\par
\textbf{Correspondence:}\hspace{4bp}\textcolor{heading}{dongyh@sjtu.edu.cn}\par}
\end{minipage}}
\noindent\begin{tikzpicture}
\node[fill=titlefill,rounded corners=9bp,anchor=north west,inner xsep=\cardpadding,inner ysep=15.5bp,outer sep=0pt] {\usebox{\titlecard}};
\end{tikzpicture}\par
\vspace{8bp}
\noindent\begin{minipage}{\linewidth}
  \captionsetup{type=figure}
  \centering
  \includegraphics[width=\linewidth]{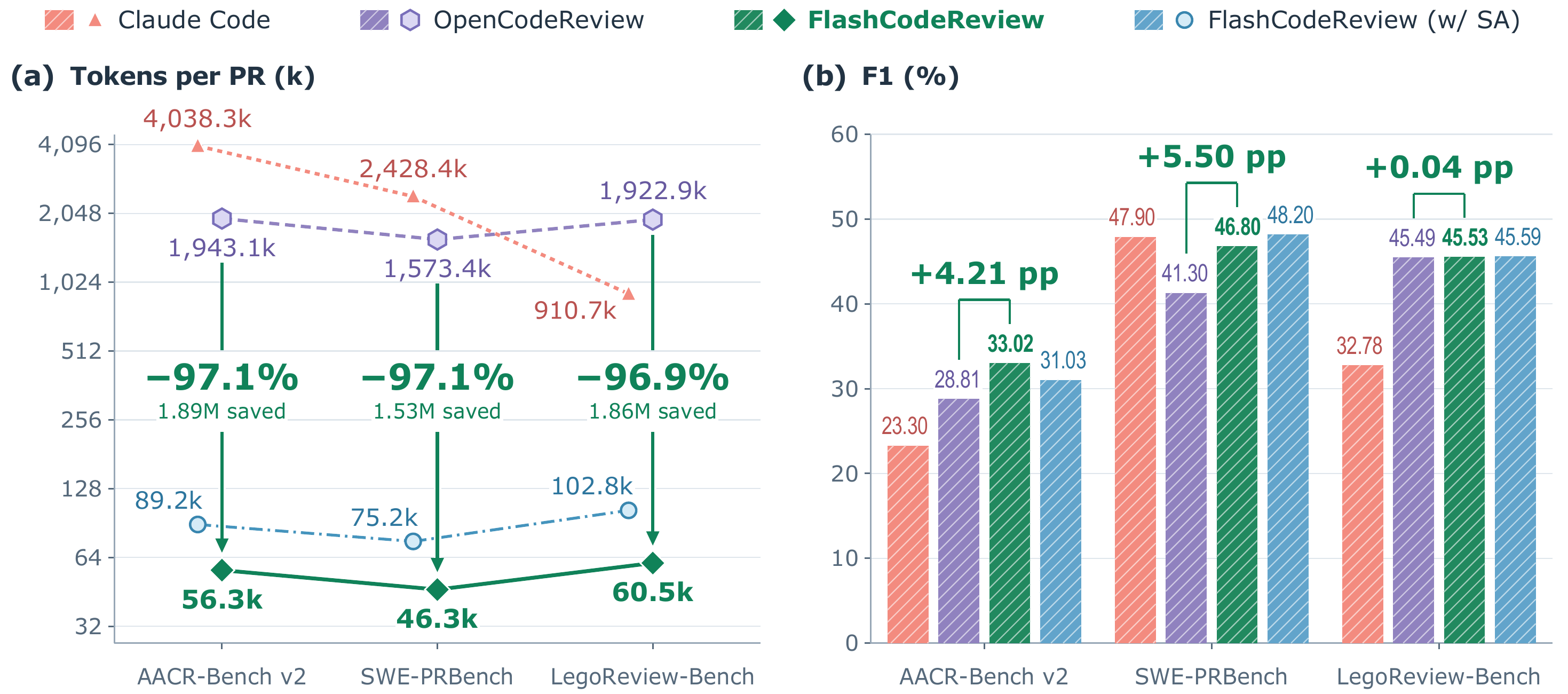}\par
  \caption{Review efficiency and F1 across three benchmarks.
    Panels (a) show mean token use per PR on logarithmic scales. Panel (b) shows F1.
    The annotations report token savings and F1 gains relative to baselines}
  \label{fig:cover-review-results}
\end{minipage}\par
\vfill
\noindent\begin{minipage}{\linewidth}
  \setlength{\parskip}{0pt}
  \fontsize{8.2bp}{10.3bp}\selectfont
  \hrule width 0.4\linewidth height 0.4bp
  \vspace{3bp}
  \noindent\makebox[15bp][r]{\textsuperscript{*}}Work done during research internships at RISE-X Lab, School of Computer Science, Shanghai Jiao Tong University.\par
  \noindent\makebox[15bp][r]{\Letter}: Corresponding author.\par
\end{minipage}\par
\restoregeometry

\clearpage
\begingroup
\linespread{0.92}\selectfont
\setlength{\parskip}{.5pc}
\setlength{\intextsep}{5bp}
\section{Introduction}

Coding agents are helping developers write code significantly faster~\citep{peng2023developer,cui2026generative}.
In September 2026, coding agents drafted over 40\% of all pull requests (PRs) on GitHub, up from just 17\% six months earlier~\citep{github2026octoverse}.
Human reviewers struggle to keep up~\citep{newman2026levelup}.
Even automated code review can be costly.
For example, a single PR review with Claude Code Review takes 20 minutes and costs \$15--\$25 on average~\citep{anthropiccodereview}.
Yet code review remains essential for identifying defects before changes are merged~\citep{bacchelli2013expectations,sadowski2018modern}.
\textbf{As agents write more code, developers increasingly rely on code review to ensure code quality.}

In code generation, agents rely primarily on \textbf{depth-first reasoning}.
Each edit changes the program state.
Subsequent decisions depend heavily on previous actions and their execution feedback~\citep{dong2024selfcollaboration, chen2024selfdebug}.
ReAct is a prominent example of this reasoning paradigm~\citep{yao2023react}.
Existing code review agents have widely adopted the same paradigm~\citep{li2026opencodereview}.
However, code review starts with a given change.
The central task is to evaluate hypotheses about the defects that the change may introduce.
Most of these hypotheses can be evaluated independently.
When an agent examines them sequentially along a single reasoning trajectory, early hypotheses can steer subsequent reasoning, leaving other hypotheses insufficiently explored.
Longer trajectories incur substantial time and token costs~\citep{charoenwet2026agentic}.
\textbf{Depth-first reasoning is therefore ill-suited to code review.}

\textbf{We argue that code review should prioritize breadth-first reasoning.}
Since the change is known from the outset, agents can gather its relevant dependencies in advance.
Seeing the change alongside these dependencies often lets a reviewer assess a defect hypothesis in a single pass.
Agents can share this evidence while reasoning independently.
They examine the change in parallel from complementary perspectives, each formulating and evaluating its own hypotheses.
An agent investigates a hypothesis further only when the initial evidence is inconclusive.
The system then pools the candidate findings and verifies them against the code to filter out false positives.
The goal is to examine more hypotheses thoroughly while avoiding the cost of extending a single reasoning trajectory.

In this paper, we introduce \textbf{FlashCodeReview, an efficient code review system built on breadth-first reasoning}.
For each group of functionally related changes, FlashCodeReview brings together the changes and their relevant dependencies in a shared context before reasoning begins.
To gather this code evidence up front, it uses the edit locations and symbols in the diff to select source windows around the edits, relevant definitions, and call sites.
The General Agent and Scenario Agent independently examine this evidence in parallel from complementary perspectives.
The former checks for implementation errors, while the latter compares the old and new code under the same scenario to identify regressions.
The two agents reuse the same initial evidence when their budgets match.
Only when the initial evidence is insufficient do agents request further evidence through parallel retrieval.
Each agent can request one batch of parallel Git reads per group.

Across all three code review benchmarks, FlashCodeReview achieves higher F1 scores than the four evaluated state-of-the-art methods.
The two variants achieve speedups of up to \mbox{7.3\(\times\)} over \mbox{OpenCodeReview} and use up to 97.1\% fewer tokens per PR (Figure~\ref{fig:cover-review-results}).
Across five models, the full system reduces review time and uses fewer tokens per PR while maintaining or improving F1.
In a separate timed evaluation on AACR-Bench v2, FlashCodeReview returned complete reports within 60 seconds for 97.4\% of PRs, compared with 13.9\% for OpenCodeReview.

\vspace{3.5bp}
Our contributions are summarized below.
\begin{list}{\textcolor[HTML]{153F31}{\textbullet}}{%
  \setlength{\leftmargin}{1.2 em}%
  \setlength{\labelwidth}{0.85em}%
  \setlength{\labelsep}{0.35em}%
  \setlength{\topsep}{5.5bp}%
  \setlength{\partopsep}{0.5pt}%
  \setlength{\itemsep}{4bp}%
  \setlength{\parsep}{0pt}%
}
  \item We identify a fundamental limitation of existing code review agents. Their reliance on depth-first reasoning can leave many potential defects insufficiently explored.
  \item We introduce FlashCodeReview, which gathers code evidence up front so agents can examine it in parallel from complementary perspectives. Agents request further evidence through parallel retrieval only when the initial evidence is insufficient.
  \item We introduce System Graphs to characterize code evidence and its dependencies and quantify evidence coverage. Our theoretical analysis shows when code evidence suffices to verify an issue in one pass and when complementary reviews find more distinct issues on average.
  \item We evaluate FlashCodeReview across three code review benchmarks and five language models. Our results show that FlashCodeReview substantially reduces review time and uses fewer tokens per PR while maintaining or improving F1.
\end{list}

\par
\endgroup
\begingroup
\linespread{0.92}\selectfont
\setlength{\textfloatsep}{8bp}
\captionsetup{skip=4bp}
\setlength{\parskip}{.5pc}
\setlength{\intextsep}{5bp}
\titlespacing*{\section}{0pt}{13bp}{6bp}
\titlespacing*{\subsection}{0pt}{6bp}{3bp}
\clearpage
\begin{figure}[!t]
  \centering
  \includegraphics[width=\textwidth,trim=0bp 2.5bp 0bp 2.5bp]{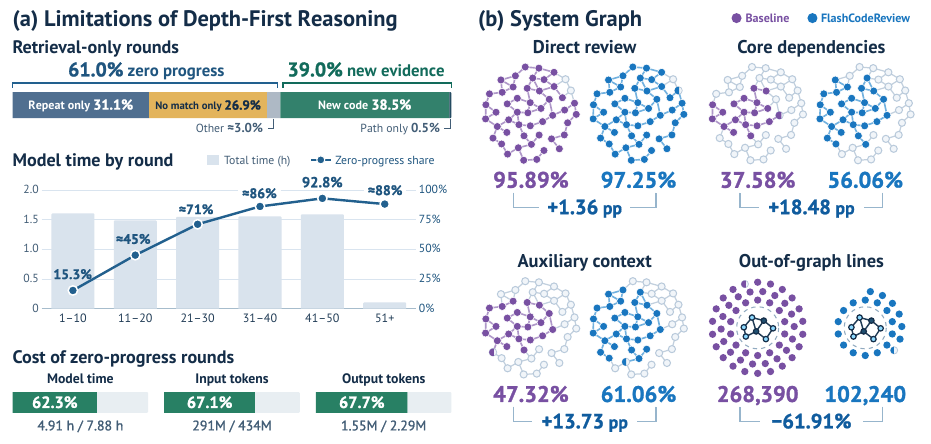}
  \caption{Evidence retrieval on AACR-Bench v2. (a) OpenCodeReview's retrieval outcomes and costs (\hyperref[app:retrieval-progress]{Appendix~\ref*{app:retrieval-progress}}). A zero-progress round yields neither a new nonblank source line nor a new file path. In the middle plot, bars show total model time and the line shows the share spent on zero-progress rounds. (b) System Graph.}
  \label{fig:retrieval-overhead}
  \label{fig:evidence-coverage}
\end{figure}

\section{Motivation}
\label{sec:motivation}

\subsection{Limitations of Depth-First Reasoning}
\label{sec:repeated-retrieval}

In depth-first reasoning, an agent pursues one line of inquiry.
Each step guides the next retrieval decision.
Reviewers need to examine a change alongside its relevant dependencies.
Tracing function calls, data dependencies, and control-flow dependencies across files one retrieval round at a time turns code review into a long-horizon task.
As the number of retrieval rounds increases, \textbf{the growing review context causes severe state drift.}
Agents gradually lose sight of the original review goal and struggle to track the code evidence they have gathered and the questions that remain unresolved.
This leads to repeated or unsuccessful retrieval.
We analyzed retrieval rounds in OpenCodeReview on AACR-Bench v2.
As Figure~\ref{fig:retrieval-overhead}(a) shows, 61.0\% of retrieval-only rounds yielded no new code evidence, mainly because \textbf{agents retrieved only code they had already seen or found no matches.}
The share of model time spent on these zero-progress rounds rose from 15.3\% in the first 10 rounds to 92.8\% in rounds 41--50.
Across all retrieval-only rounds, zero-progress rounds accounted for 62.3\% of total model time and roughly two-thirds of both input and output tokens.

With depth-first reasoning, agents keep deciding what to retrieve even as later rounds yield less new evidence.
Since the change is known from the outset, \textbf{we can gather its relevant dependencies up front.}
Agents can then assess different hypotheses in parallel using this shared evidence.

\subsection{Evidence Analysis with System Graphs}
\label{sec:evidence-coverage}

How much of the evidence needed for breadth-first reasoning can we gather up front?
To answer this question, we identify the source lines needed to verify a potential issue and the dependencies between them.
We then measure the fraction of these lines included in the initial evidence.

\textbf{We introduce the \hyperref[app:system-graph-annotation]{\textcolor{ink}{System Graph}} to characterize code evidence and its dependencies.}
For each reference comment, we annotate the relevant source lines and the dependencies between them.
In this line-level graph, nodes represent nonblank source lines and edges represent function calls, data dependencies, or control-flow dependencies.
As shown in Figure~\ref{fig:evidence-coverage}(b), the graph has three nested layers centered on the change under review.
The innermost layer (Direct Review) contains the source lines cited in the reference comment and the corresponding changes.
The second layer (Core Dependencies) adds the dependencies needed to verify the issue.
The outermost layer (Auxiliary Context) adds function signatures, relevant conditions, and alternative evidence to help reviewers understand the issue.
Out-of-Graph Lines are source lines in the model's input that fall outside all three layers for a PR.
We compared the initial evidence coverage of OpenCodeReview and FlashCodeReview on AACR-Bench v2.
As Figure~\ref{fig:evidence-coverage}(b) shows, the gap in evidence coverage becomes more apparent in the outer layers.
In particular, FlashCodeReview read \textbf{61.91\%} fewer distinct out-of-graph lines over the full review.

\textbf{The change itself provides important clues for locating relevant dependencies}, so much of the evidence needed to assess it can be gathered up front.
Agents can then examine the change alongside its relevant dependencies and reason directly over this evidence.

\par
\clearpage
\endgroup
\section{Related Work}

As PR volume grows, automated code review systems can flag potential issues for human reviewers, who decide what to fix and whether to merge a PR~\citep{cui2026generative,vijayvergiya2024autocommenter,anthropiccodereview,tantithamthavorn2026rovodev}.
Reviewers assess changes for functional correctness, maintainability, and adherence to coding standards~\citep{davila2021modernreview,yang2026roadmap}.
Automated code review systems assess change quality, generate review comments, and suggest revisions~\citep{li2022codereviewer,tufano2022pretrained}.
Reviewing an entire PR can require repository-level context~\citep{lu2025defectreview}.
To help reviewers assess a change's cross-file impact, repository-aware systems and benchmarks include PR descriptions, relevant source code, and information about the change's dependencies in the review context~\citep{zhang2025laura,hu2026contextcrbench,zeng2026swrbench,zhang2026aacrbench}.
Multi-agent systems distribute files or review tasks among agents and aggregate their findings~\citep{tang2024codeagent,ren2025hydra}.
To make reviews more comprehensive and reduce false positives, code review systems can use specialized agents~\citep{li2026revagent}, interleave reasoning and retrieval over multiple rounds, or verify findings in a separate pass~\citep{li2026opencodereview,tantithamthavorn2026hallujudge}.
Additional model calls and context processing can increase review time and inference costs~\citep{li2026singleagent,yang2026reviewagents}.
However, pursuing a single line of reasoning in greater depth does not necessarily lead to a more comprehensive review.
\mbox{FlashCodeReview} gathers code evidence up front, bringing the change and its relevant dependencies together in a shared context.
Its agents examine this evidence in parallel from complementary perspectives.
\textbf{To the best of our knowledge, \mbox{FlashCodeReview} is the first code review system to adopt breadth-first reasoning as its primary reasoning paradigm.}

\begingroup
\linespread{1}\selectfont
\setlength{\parskip}{2.5bp plus 0.4bp minus 0.4bp}
\setlength{\abovedisplayskip}{4bp plus 1bp minus 1bp}
\setlength{\belowdisplayskip}{4bp plus 1bp minus 1bp}
\setlength{\abovedisplayshortskip}{2bp}
\setlength{\belowdisplayshortskip}{4bp}
\setlength{\textfloatsep}{10bp plus 1bp minus 1bp}
\titlespacing*{\section}{0pt}{13bp}{7bp}
\titlespacing*{\subsection}{0pt}{9bp}{4.5bp}
\section{FlashCodeReview}
\label{sec:flashcodereview}

As Section~\ref{sec:repeated-retrieval} shows, many retrieval rounds consume model time without yielding new code evidence.
Since the change itself helps locate relevant dependencies (Section~\ref{sec:evidence-coverage}), FlashCodeReview gathers code evidence up front.
The General Agent and Scenario Agent implement breadth-first reasoning by testing different hypotheses in parallel against this shared evidence.
As Figure~\ref{fig:method-overview} shows, either agent can request follow-up retrieval if evidence is missing.
PR-level synthesis combines their findings into a single review report.
\hyperref[app:method-configuration]{Appendix~\ref*{app:method-configuration}} gives the implementation settings.

\subsection{Gathering Evidence First for Breadth-First Reasoning}
\label{sec:code-evidence-construction}

A change to a function may require corresponding changes to callers in other files~\citep{zhang2025laura,lu2025defectreview}.
FlashCodeReview groups changed files by feature so that agents can examine these changes in a shared context.
Let $S^{-}$ and $S^{+}$ be the Git merge-base and PR-head snapshots, and let $\Delta=\operatorname{Diff}(S^{-},S^{+})$ be the PR diff.
The function $\operatorname{Gate}$ selects files based on the review scope, repository path rules, supported file types, and diff budget.
For larger PRs, a model proposes change groups based on file paths, change types, and counts of added and deleted lines.
FlashCodeReview validates the assignments, gives each unassigned file its own group, and splits oversized groups.
If grouping fails, it reviews each file separately.
\begin{equation}
\label{eq:change-groups}
P_{\mathrm{review}}=\operatorname{Gate}(\Delta),
\qquad
P_{\mathrm{review}}=\biguplus_{i=1}^{m}G_i,
\qquad
\Delta_i=\left.\Delta\right|_{G_i}.
\end{equation}
Each selected file belongs to exactly one change group $G_i$, and $\Delta_i$ is its group diff.
FlashCodeReview reviews groups in parallel. Evidence can span groups and include unchanged files.

\begin{figure}[!t]
  \centering
  \includegraphics[width=\linewidth]{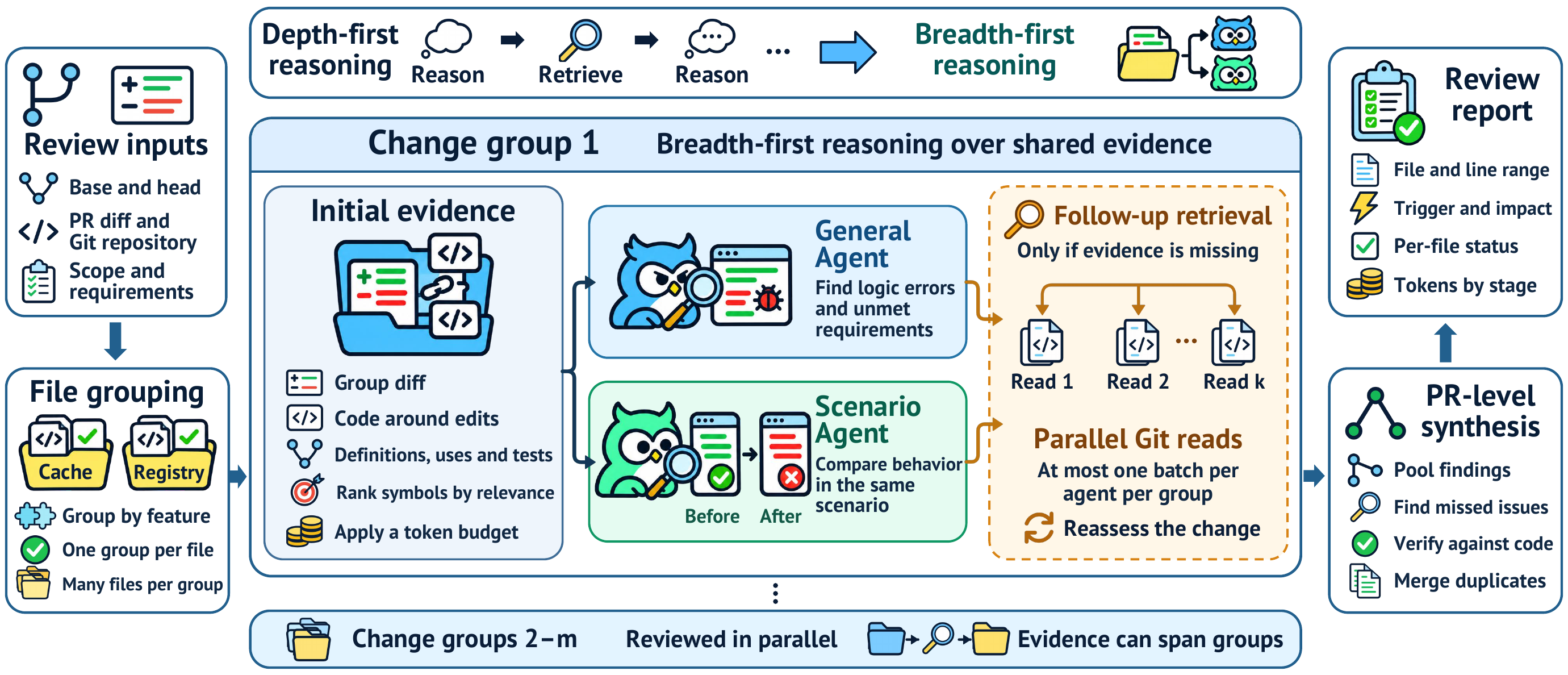}
  \caption{From depth-first to breadth-first reasoning. FlashCodeReview reviews change groups in parallel. Within each group, two agents independently assess defect hypotheses using shared evidence. Each agent can request at most one batch of parallel Git reads if evidence is missing.}
  \label{fig:method-overview}
\end{figure}

In Figure~\ref{fig:evidence-coverage}(b), the two systems differ most in their initial coverage of core dependencies.
To locate them, FlashCodeReview uses the edit locations and symbols in $\Delta_i$.
It collects source windows $W_i^{\mathrm{local}}$ containing the code around the edits at the PR head.
It ranks symbols from added and deleted lines by relevance and searches the Git repository for their definitions, uses, and tests to construct $W_i^{\mathrm{symbol}}$.
Each window records its snapshot, path, and line range.
FlashCodeReview merges overlapping windows from the same file and snapshot, applies the token budget $B_i$, and combines the selected windows with the group diff to form the initial evidence $E_i^{(0)}$.
\begin{equation}
\label{eq:initial-evidence}
W_i^{(0)}=\operatorname{Merge}_{B_i}\!\left(W_i^{\mathrm{local}}\cup W_i^{\mathrm{symbol}}\right),
\qquad E_i^{(0)}=(\Delta_i,W_i^{(0)}).
\end{equation}
The review prompt also includes summaries of other changed files, language-specific rules, and any supplied requirements.
The two agents share the initial evidence when their budgets match and add follow-up evidence independently.

\subsection{Follow-Up Retrieval with Parallel Git Reads}
\label{sec:targeted-parallel-search}

The initial evidence may include a changed call but omit the function's definition and a relevant test.
An agent that needs both can request them together.
To limit repeated retrieval (Section~\ref{sec:repeated-retrieval}), FlashCodeReview allows at most one batch of parallel Git reads per agent per change group by default.
For group $G_i$, agent $a$ returns candidate findings $C_{i,a}^{(0)}$, the files it checked, and any requests for missing evidence.
Each request specifies a revision and either a file and line number or a symbol.
If the agent makes no requests, $C_{i,a}=C_{i,a}^{(0)}$.
Otherwise, FlashCodeReview removes duplicate requests and executes the remaining Git reads in parallel.
The agent merges the returned source windows $W_{i,a}^{\mathrm{follow}}$ with its initial evidence and reassesses the change.
\begin{equation}
\label{eq:parallel-retrieval}
C_{i,a}=\operatorname{Recheck}_a\!\left(
  \Delta_i,\operatorname{Merge}(W_i^{(0)}\cup W_{i,a}^{\mathrm{follow}})
\right).
\end{equation}
The follow-up prompt lists any evidence that could not be retrieved.
If reassessment fails, \mbox{FlashCodeReview} retains the initial findings and marks incomplete files in the review report.
\hyperref[sec:follow-up-effect]{Appendix~\ref*{sec:follow-up-effect}} examines the effect of allowing more rounds.

\subsection{Checking Scenario-Specific Requirements Across Revisions}
\label{sec:scenario-based-code-review}

Even when the initial evidence includes a function and its callers, a review focused on the function's logic may miss a regression that affects a particular caller.
The two agents therefore examine the shared evidence in parallel from complementary perspectives.
The General Agent checks for logic errors and unmet requirements.
The Scenario Agent compares behavior before and after the change under the same scenario $s$, holding the caller, input, and preconditions fixed.
Let $\widehat b^{-}(s)$ and $\widehat b^{+}(s)$ denote the behaviors inferred from the old and new code.
For a constraint $K(s)$ expected to hold in both versions, the agent flags a potential regression if the old behavior satisfies $K(s)$ and the new behavior violates it.
\begin{equation}
\label{eq:behavioral-regression}
\widehat b^{-}(s)\models K(s),
\qquad
\widehat b^{+}(s)\not\models K(s).
\end{equation}
The Scenario Agent identifies the trigger, the change responsible for the regression, and its impact on the caller.

PR-level synthesis pools the agents' findings across change groups.
Additional review looks for missed issues and contributes candidate findings $C_{\mathrm{extra}}$.
During refinement, FlashCodeReview verifies the pooled findings against the code and merges duplicates that share a root cause and require the same fix.
\begin{equation}
\label{eq:pr-synthesis}
C_{\mathrm{pool}}:=\left(\bigcup_{i,a}C_{i,a}\right)\cup C_{\mathrm{extra}},
\qquad
\mathcal F=\operatorname{Consolidate}\!\left(\operatorname{Verify}(C_{\mathrm{pool}})\right).
\end{equation}
For each final finding in $\mathcal F$, the review report identifies the file and line range and describes the trigger and impact. It also records per-file status and token use by stage.
\par
\endgroup

\newpage
\begingroup
\linespread{1}\selectfont
\setlength{\parskip}{2.5bp plus .4bp minus .4bp}
\setlength{\abovedisplayskip}{4bp}
\setlength{\belowdisplayskip}{4bp}
\setlength{\abovedisplayshortskip}{2bp}
\setlength{\belowdisplayshortskip}{3bp}
\setlength{\topsep}{3bp}
\titlespacing*{\subsection}{0pt}{9bp}{4.5bp}
\section{Theoretical Analysis}
\label{sec:theoretical-analysis}

\subsection{From Depth-First to Breadth-First Reasoning}
\label{sec:theory-breadth}

A regression found after several rounds may already be verifiable from the initial evidence.

\begin{lemma}[{\hyperref[app:evidence-sufficiency]{Evidence sufficiency}}]
\label{lem:evidence-sufficiency}
Fix the change, its requirements, and the scenario. The initial evidence suffices to verify a regression if and only if every repository in which the change does not cause that regression differs from the actual one on at least one of the supplied source spans.
\end{lemma}

Even with this evidence, a reviewer checking a function body may overlook a caller that still uses the old signature.
Let $p_G(u)$ and $p_S(u)$ denote the probabilities that the General Agent and Scenario Agent, respectively, identify and substantiate issue $u$ from the same evidence.

\begin{lemma}[{\hyperref[app:reasoning-breadth]{Breadth-first reasoning}}]
\label{lem:reasoning-breadth}
For independent reviews of the same evidence, replacing a second general review with a scenario review changes the expected number of distinct issues the two reviews uncover by
\begin{equation}
\label{eq:reasoning-breadth}
\sum_{u}\bigl(1-p_G(u)\bigr)\bigl(p_S(u)-p_G(u)\bigr).
\end{equation}
\end{lemma}

The Scenario Agent can add more findings than a second general review even if it finds fewer issues on its own. Its advantage matters most on regressions the General Agent is likely to miss.

\subsection{Joint Access to Code Evidence}
\label{sec:theory-evidence}

\begin{lemma}[{\hyperref[app:joint-evidence]{Joint access}}]
\label{lem:joint-evidence}
Suppose a reviewer can examine the first $K$ spans of each request in priority order. Let $r_q(x)$ be the rank of span $x$ in request $q$, or $\infty$ if absent. Let $\mathcal R_u$ contain all minimal sets of spans sufficient to verify issue $u$. A single request suffices exactly when
\begin{equation}
\label{eq:theory-evidence-threshold}
\min_{q}\min_{R\in\mathcal R_u}\max_{x\in R} r_q(x)\le K.
\end{equation}
\end{lemma}

Even full line coverage can leave a function and its callers in separate requests. Grouping related changes can bring them together in a shared context.

\subsection{Follow-Up Retrieval Latency}
\label{sec:theory-latency}

\begin{lemma}[{\hyperref[app:retrieval-latency]{Review time saved}}]
\label{lem:retrieval-latency}
A pass waits for independent Git reads of durations $t_j$. Let $T$ be the review time with sequential reads and $B$ the longest path length bypassing the batch (zero if none). With other tasks fixed and no dispatch overhead, starting the reads together saves
\begin{equation}
\label{eq:theory-latency-difference}
\min\bigl\{\textstyle\sum_j t_j-\max_j t_j,\ T-B\bigr\}.
\end{equation}
\end{lemma}

Another pass can thus limit the time saved by parallel retrieval.
\hyperref[app:theoretical-proofs]{Appendix~\ref*{app:theoretical-proofs}} gives the proofs.
\par
\endgroup

\section{Experiments}

We compare FlashCodeReview with Claude Code's review plugin~\citep{anthropicclaudecode},
Codex CLI~\citep{openaicodex}, GitHub Copilot CLI~\citep{githubcopilotcli},
and OpenCodeReview~\citep{li2026opencodereview}.
Our benchmarks are AACR-Bench~v2~\citep{zhang2026aacrbench}, SWE-PRBench~\citep{kumar2026sweprbench},
and \mbox{LegoReview-Bench}~\citep{wang2026legoreview}.
Our main experiments use DeepSeek-V4.1-Flash~\citep{deepseek2026v41flash}
for review and judging with thinking disabled.
\hyperref[app:retrieval-progress]{Appendices~\ref*{app:retrieval-progress}}--\hyperref[app:thinking-enabled]{\ref*{app:thinking-enabled}}
report additional experiments.

\subsection{Main Results}
\label{sec:main-results}

In Table~\ref{tab:main-results}, FlashCodeReview (w/ SA) achieves higher F1 than all external baselines on each benchmark.
The variant without the Scenario Agent leads on AACR-Bench v2, and the full system leads on SWE-PRBench and LegoReview-Bench.
Adding the Scenario Agent improves recall on all three benchmarks.
Both configurations have lower mean review time and token use per PR than every external baseline on each benchmark.
Compared with OpenCodeReview, the full system achieves a 3.0--7.3\(\times\) speedup and uses 94.7--95.4\% fewer tokens per PR.
On SWE-PRBench, for example, mean review time falls from 55.06 to 8.84 seconds per PR, and mean token use drops from 1.57 million to 75.2 thousand.
The configuration without the Scenario Agent uses the fewest tokens on every benchmark.

\begin{table}[!htbp]
  \centering
  \caption{Main code review results. F1, precision, and recall are percentages.
    Time and tokens are means per PR, and k denotes thousands of tokens.
    \mbox{FlashCodeReview} denotes the configuration without the Scenario Agent and \mbox{FlashCodeReview (w/ SA)} denotes the full system.
    Bold marks the best value for each metric within each
    dataset.}
  \label{tab:main-results}
  \small
  \setlength{\tabcolsep}{4pt}
  \begin{tabular*}{\linewidth}{@{\extracolsep{\fill}}llccccc@{}}
    \toprule
    Dataset & Method & F1 & Precision & Recall & Time (s/PR) & Tokens/PR \\
    \midrule
    \multirow{6}{*}{AACR-Bench v2}
      & Claude Code       & 23.30 & 20.74 & 26.58 & 159.53 & 4,038.3k \\
      & Codex             & 16.42 & 34.16 & 10.81 & 79.17 & 852.4k \\
      & GitHub Copilot CLI & 16.99 & 29.44 & 11.94 &  74.31 & 1,304.1k \\
      & OpenCodeReview    & 28.81 & 30.44 & 27.34 & 110.40 & 1,943.1k \\
      & FlashCodeReview (w/ SA) & 31.03 & 31.10 & \textbf{30.96} & \textbf{15.04} & 89.2k \\
      & FlashCodeReview & \textbf{33.02} & \textbf{36.28} & 30.30 & 15.38 & \textbf{56.3k} \\
    \midrule
    \multirow{6}{*}{SWE-PRBench}
      & Claude Code             & 47.90 & 50.50 & \textbf{62.60} & 74.43 & 2,428.4k \\
      & Codex                   & 40.30 & \textbf{56.90} & 39.20 & 58.18 & 730.1k \\
      & GitHub Copilot CLI       & 20.90 & 32.20 & 20.90 & 41.75 & 733.7k \\
      & OpenCodeReview          & 41.30 & 49.40 & 51.00 & 55.06 & 1,573.4k \\
      & FlashCodeReview (w/ SA) & \textbf{48.20} & 52.80 & 62.20 & 8.84 & 75.2k \\
      & FlashCodeReview & 46.80 & 56.50 & 54.70 & \textbf{7.83} & \textbf{46.3k} \\
    \midrule
    \multirow{6}{*}{LegoReview-Bench}
      & Claude Code            & 32.78          & 45.54          & 35.90          & 92.27          & 910.7k         \\
      & Codex                  & 38.80          & 50.92          & 40.52          & 41.02          & 820.0k         \\
      & GitHub Copilot CLI     & 44.90          & \textbf{52.88} & 45.34          & 210.82         & 925.3k         \\
      & OpenCodeReview          & 45.49          & 47.41          & 49.57          & 39.03          & 1,922.9k       \\
      & FlashCodeReview (w/ SA) & \textbf{45.59} & 45.09          & \textbf{59.69} & 13.00          & 102.8k         \\
      & FlashCodeReview & 45.53          & 45.75          & 54.78          & \textbf{10.56} & \textbf{60.5k} \\
    \bottomrule
  \end{tabular*}
\end{table}

\begin{samepage}
\subsection{Comparison Across Models}
\label{sec:model-comparison}

On AACR-Bench v2, we compare OpenCodeReview with both FlashCodeReview variants
across DeepSeek-V4.1-Flash~\citep{deepseek2026v41flash},
Claude Sonnet 5.5~\citep{anthropic2026sonnet55},
Qwen4-Max~\citep{alibaba2026qwen4max},
GPT-6.3 Astra~\citep{openai2026gpt63astra}, and Kimi K3.1 Pro~\citep{moonshotkimik31pro}.
Across the five models (Table~\ref{tab:model-comparison}), FlashCodeReview (w/ SA) achieves a 1.4--7.3\(\times\) speedup and uses 59.6--95.4\% fewer tokens per PR than OpenCodeReview.
Its F1 is higher with four models and with Qwen4-Max.
\par
\end{samepage}

\begin{table}[!htbp]
  \centering
  \caption{Code review results on AACR-Bench v2 by model. F1, precision, and recall
    are percentages. Time and tokens are means per PR, and k denotes thousands of
    tokens.}
  \label{tab:model-comparison}
  \small
  \setlength{\tabcolsep}{3pt}
  \begin{tabular*}{\linewidth}{@{\extracolsep{\fill}}llccccc@{}}
    \toprule
    Model & Method & F1 & Precision & Recall & Time (s/PR) & Tokens/PR \\
    \midrule
    \multirow{3}{*}{DeepSeek-V4.1-Flash}
      & OpenCodeReview          & 28.81 & 30.44 & 27.34 & 110.40 & 1,943.1k \\
      & FlashCodeReview (w/ SA) & 31.03 & 31.10 & \textbf{30.96} & \textbf{15.04} & 89.2k \\
      & FlashCodeReview & \textbf{33.02} & \textbf{36.28} & 30.30 & 15.38 & \textbf{56.3k} \\
    \midrule
    \multirow{3}{*}{Claude Sonnet 5.5}
      & OpenCodeReview          & 30.00          & 29.50          & \textbf{30.60} & 237.87         & 962.3k         \\
      & FlashCodeReview (w/ SA) & \textbf{31.70} & 36.40          & 28.00          & 96.80          & 168.9k         \\
      & FlashCodeReview & 29.60          & \textbf{39.00} & 23.90          & \textbf{47.95} & \textbf{97.5k} \\
    \midrule
    \multirow{3}{*}{Qwen4-Max}
      & OpenCodeReview          & \textbf{26.40} & 20.40 & \textbf{37.30} & 261.05 & 2,641.0k \\
      & FlashCodeReview (w/ SA) & \textbf{26.40} & 27.80 & 25.10 & 63.15 & 121.8k \\
      & FlashCodeReview & 25.10 & \textbf{34.10} & 19.90 & \textbf{45.80} & \textbf{73.6k} \\
    \midrule
    \multirow{3}{*}{GPT-6.3 Astra}
      & OpenCodeReview          & 23.50          & 19.70          & \textbf{29.10} & 66.45          & 291.4k         \\
      & FlashCodeReview (w/ SA) & \textbf{24.10} & 23.60          & 24.60          & 38.12          & 117.6k         \\
      & FlashCodeReview & 23.70          & \textbf{25.00} & 22.50          & \textbf{33.59} & \textbf{68.2k} \\
    \midrule
    \multirow{3}{*}{Kimi K3.1 Pro}
      & OpenCodeReview          & 22.40          & 27.40          & \textbf{18.90} & 127.52         & 304.3k         \\
      & FlashCodeReview (w/ SA) & \textbf{23.70} & 35.30          & 17.80          & 88.43          & 82.8k          \\
      & FlashCodeReview & 22.60          & \textbf{36.20} & 16.40          & \textbf{80.44} & \textbf{51.0k} \\
    \bottomrule
  \end{tabular*}
\end{table}

\begingroup
\linespread{1.055}\selectfont
\setlength{\columnsep}{8bp}
\setlength{\parskip}{4bp plus 0.6bp minus 0.4bp}
\titlespacing*{\subsection}{0pt}{10bp}{6bp}
\noindent
\begin{minipage}{\linewidth}
\subsection{Review Efficiency and Report Completion}
\label{sec:review-efficiency}

On AACR-Bench v2, FlashCodeReview achieved an F1 of 31.03\%, compared with
28.81\% for OpenCodeReview (Table~\ref{tab:main-results}). Mean review time was
15.04 versus 110.40 seconds per PR, and mean token use was 89.2k versus 1,943.1k.
In separate runs on the same 151 PRs, FlashCodeReview returned 147 complete
reports within 60 seconds, compared with 21 for OpenCodeReview (Fig.~\ref{fig:review-efficiency}).

\smallskip
\captionsetup{type=figure}
{\centering
  \includegraphics[width=\linewidth]{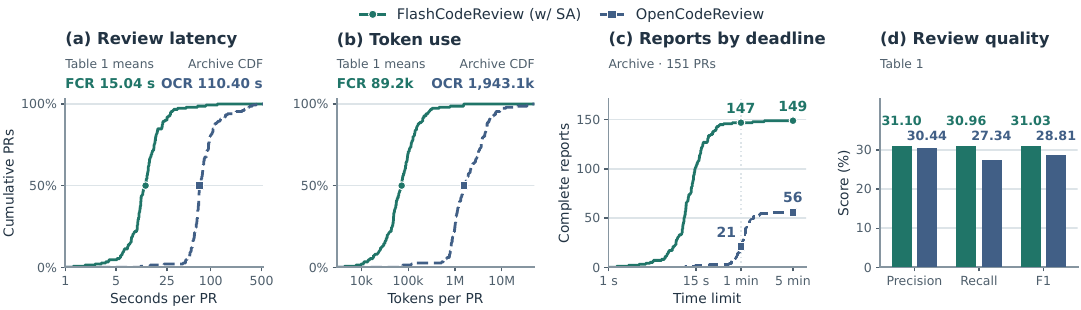}\par}
\caption{Review efficiency and quality on AACR-Bench v2.
    The curves in (a) and (b) show review time and recorded token use for all
    archived attempts, including incomplete reviews. Panel (c) counts only complete
    reports. The means above the curves and the scores in (d) come from
    Table~\ref{tab:main-results}.}
\label{fig:review-efficiency}
\end{minipage}
\par

\par\addvspace{11bp plus 1bp minus 1bp}
\noindent
\begin{minipage}{\linewidth}
\subsection{Ablation Study}
\label{sec:main-ablations}
\setlength{\parskip}{4bp plus 0.6bp minus 0.4bp}

\setlength{\intextsep}{0pt}
\begin{wraptable}[9]{r}{0.5\textwidth}
  \centering
  \small
  \caption{Component ablations on SWE-PRBench.}
  \label{tab:main-ablations}
  \fontsize{8bp}{10.85bp}\selectfont
  \setlength{\tabcolsep}{1.6pt}
  \begin{tabular*}{\linewidth}{@{\extracolsep{\fill}}lcccc@{}}
    \toprule
    Method & F1 & Precision & Recall & Tokens/PR \\
    \midrule
    FlashCodeReview & \textbf{48.20\%} & 52.80\% & 62.20\% & 75.2k \\
    w/o Follow-Up & 46.70\% & 51.00\% & 59.20\% & 68.9k \\
    w/o Scenario Agent & 46.80\% & \textbf{56.50\%} & 54.70\% & 46.3k \\
    w/o Additional Review & 42.40\% & 52.20\% & 49.80\% & 57.3k \\
    w/o Refinement & 42.00\% & 43.10\% & \textbf{62.40\%} & \textbf{44.2k} \\
    \bottomrule
  \end{tabular*}
\end{wraptable}
\raggedright\rightskip=0pt plus 2em
Table~\ref{tab:main-ablations} reports ablations of \mbox{FlashCodeReview} on \mbox{SWE-PRBench}.
\emph{w/o Follow-Up} disables parallel follow-up retrieval and the subsequent recheck within each change group (\hyperref[sec:targeted-parallel-search]{Section~\ref*{sec:targeted-parallel-search}}).
\emph{w/o Scenario Agent} removes scenario-based review, leaving only the General Agent to review each group (\hyperref[sec:scenario-based-code-review]{Section~\ref*{sec:scenario-based-code-review}}).
At the PR level (\hyperref[sec:scenario-based-code-review]{Section~\ref*{sec:scenario-based-code-review}}, Eq.~\eqref{eq:pr-synthesis}), \emph{w/o Additional Review} skips the passes that look for issues missed by the group reviewers, and \emph{w/o Refinement} omits the verification and consolidation of candidate findings.
All four ablations lower F1, with the largest drops in the two PR-level variants.
Without additional review, F1 falls by 5.80 percentage points, mainly due to lower recall.
Without refinement, it falls by 6.20 points, mainly due to lower precision.
On AACR-Bench~v2, \hyperref[app:scenario-only]{Appendix~\ref*{app:scenario-only}} evaluates the Scenario Agent as the sole group reviewer, and \hyperref[sec:scenario-agent-effect]{Appendix~\ref*{sec:scenario-agent-effect}} compares it with a second general review.
\hyperref[sec:final-match-stages]{Appendix~\ref*{sec:final-match-stages}} traces when matched issues first appear, and \hyperref[app:component-ablations]{Appendix~\ref*{app:component-ablations}} reports further ablations.
\par
\end{minipage}
\par

\par\addvspace{11bp plus 1bp minus 1bp}
\noindent
\begin{minipage}{\linewidth}
\subsection{Scaling with PR Size}
\label{sec:scaling-pr-size}

To study how review efficiency scales with PR size, we split \mbox{SWE-PRBench} into four groups by the number of changed lines per PR (Table~\ref{tab:cost-by-pr-size}).
Mean token use rises with PR size for all three configurations.
Across the four groups, FlashCodeReview uses 94.8--95.9\% fewer tokens per PR than OpenCodeReview and achieves a 5.59--7.83\(\times\) speedup.
FlashCodeReview averages 140k tokens per PR in the largest group, less than one-fifth of the 754k that OpenCodeReview averages in the smallest group.
\par\medskip
\captionsetup{type=table}
\caption{Review efficiency across PR sizes on SWE-PRBench. Token savings and speedup compare the full FlashCodeReview system with OpenCodeReview. We compute savings from the rounded means shown.}
\label{tab:cost-by-pr-size}
\centering
\small
\setlength{\tabcolsep}{2pt}
\begin{tabular*}{\linewidth}{@{\extracolsep{\fill}}cccccc@{}}
  \toprule
  \multirow{2}{*}{\shortstack{Median\\changed lines}} & \multicolumn{3}{c}{Tokens/PR} & \multirow{2}{*}{Token savings} & \multirow{2}{*}{Speedup} \\
  \cmidrule(lr){2-4}
  & OpenCodeReview & FlashCodeReview (w/o SA) & FlashCodeReview & & \\
  \midrule
  28  & 754k   & 19k & 31k  & 95.9\% & $7.83\times$ \\
  77  & 1,171k & 36k & 54k  & 95.4\% & $6.11\times$ \\
  192 & 1,447k & 48k & 75k  & 94.8\% & $6.14\times$ \\
  476 & 2,922k & 83k & 140k & 95.2\% & $5.59\times$ \\
  \bottomrule
\end{tabular*}
\par
\end{minipage}
\par
\endgroup

\par
\section{Conclusion}

In code review, the change is known from the outset, so much of the evidence needed to assess it can be gathered up front.
FlashCodeReview uses breadth-first reasoning to assess different hypotheses in parallel.
Agents retrieve more code only when needed.
Across all three benchmarks, FlashCodeReview achieved higher F1 than all four baselines while reducing review time and token use.
Our comparison on AACR-Bench~v2 illustrates the value of complementary perspectives.
Given the same initial evidence, the Scenario Agent uncovered at least one additional confirmed issue in 15.2\% of PRs, compared with 4.0\% for a second general review.
Examining how the same change behaves under different scenarios can reveal issues that a single line of reasoning misses.

\bibliographystyle{plainnat}
\bibliography{references}

@misc{alibaba2026qwen4max,
  author        = {{Qwen Team}},
  title         = {{Qwen4-Max: Your New Teammate Has Arrived}},
  year          = {2026},
  url           = {https://qwen.ai/blog?id=qwen4-max}
}

@misc{alibabaaacrdata,
  author        = {{Alibaba}},
  title         = {{AACR-Bench datasets}},
  year          = {n.d.},
  url           = {https://github.com/alibaba/aacr-bench#datasets},
  urldate       = {2026-12-16},
  note          = {Accessed: 2026-12-16}
}

@misc{alibabaaacrmetrics,
  author        = {{Alibaba}},
  title         = {{AACR-Bench evaluation metrics}},
  year          = {n.d.},
  url           = {https://github.com/alibaba/aacr-bench/blob/main/docs/metrics.md},
  urldate       = {2026-12-16},
  note          = {Accessed: 2026-12-16}
}

@misc{anthropic2026sonnet55,
  author        = {{Anthropic}},
  title         = {{System Card: Claude Sonnet 5.5}},
  year          = {2026},
  month         = {September~28,},
  url           = {https://www.anthropic.com/claude-sonnet-5-5-system-card}
}

@misc{anthropicclaudecode,
  author        = {{Anthropic}},
  title         = {{Claude Code}},
  howpublished  = {Version 2.1.169},
  version       = {2.1.169},
  year          = {2026},
  month         = {June~8,},
  url           = {https://github.com/anthropics/claude-code/releases/tag/v2.1.169}
}

@misc{anthropiccodereview,
  author        = {{Anthropic}},
  title         = {{Code review}},
  howpublished  = {Claude Code Docs},
  year          = {2026},
  url           = {https://code.claude.com/docs/en/code-review},
  note          = {Updated: 2026-12-07}
}

@misc{anthropicplugin,
  author        = {{Anthropic}},
  title         = {{Code Review plugin for Claude Code}},
  year          = {n.d.},
  url           = {https://claude.com/marketplace/plugins/code-review},
  urldate       = {2026-12-16},
  note          = {Accessed: 2026-12-16}
}

@inproceedings{bacchelli2013expectations,
  author        = {Alberto Bacchelli and Christian Bird},
  title         = {{Expectations, Outcomes, and Challenges of Modern Code Review}},
  booktitle     = {ICSE},
  pages         = {712--721},
  year          = {2013}
}

@inproceedings{charoenwet2026agentic,
  author        = {Wachiraphan Charoenwet and
                   Kla Tantithamthavorn and
                   Patanamon Thongtanunam and
                   Hong Yi Lin and
                   Minwoo Jeong and
                   Ming Wu},
  title         = {{Agentic Code Review in the Terminal: A Trajectory-Level Analysis of Behavior, Cost, and Human-Alignment}},
  booktitle     = {ASE},
  pages         = {4559--4563},
  year          = {2026}
}

@inproceedings{chen2024selfdebug,
  author        = {Xinyun Chen and Maxwell Lin and Nathanael Sch{\"a}rli and Denny Zhou},
  title         = {{Teaching Large Language Models to Self-Debug}},
  booktitle     = {ICLR},
  year          = {2024}
}

@book{cormen2022algorithms,
  author        = {Thomas H. Cormen and Charles E. Leiserson and Ronald L. Rivest and Clifford Stein},
  title         = {{Introduction to Algorithms}},
  publisher     = {MIT Press},
  edition       = {4th},
  isbn          = {978-0-262-04630-5},
  year          = {2022}
}

@article{cui2026generative,
  author        = {Kevin Zheyuan Cui and
                   Mert Demirer and
                   Sonia Jaffe and
                   Leon Musolff and
                   Sida Peng and
                   Tobias Salz},
  title         = {{The Effects of Generative AI on High-Skilled Work: Evidence from Three Field Experiments with Software Developers}},
  journal       = {Manag. Sci.},
  volume        = {72},
  number        = {11},
  pages         = {9408--9420},
  year          = {2026}
}

@article{davila2021modernreview,
  author        = {Nicole Davila and Ingrid Nunes},
  title         = {{A systematic literature review and taxonomy of modern code review}},
  journal       = {J. Syst. Softw.},
  volume        = {177},
  pages         = {110951},
  year          = {2021}
}

@article{deepseek2026v41flash,
  author        = {{DeepSeek-AI}},
  title         = {{DeepSeek-V4.1-Flash: Pushing the Limits of KV Cache Compression}},
  journal       = {arXiv preprint arXiv:2609.19969},
  year          = {2026},
  archivePrefix = {arXiv},
  eprint        = {2609.19969}
}

@article{dong2024selfcollaboration,
  author        = {Yihong Dong and Xue Jiang and Zhi Jin and Ge Li},
  title         = {{Self-Collaboration Code Generation via ChatGPT}},
  journal       = {ACM Transactions on Software Engineering and Methodology},
  volume        = {33},
  number        = {7},
  pages         = {189:1--189:38},
  year          = {2024}
}

@misc{github2026octoverse,
  author        = {{GitHub Staff}},
  title         = {{Octoverse: Commits, pushes, reach new highs in 2026 as developers build with agents}},
  year          = {2026},
  month         = {October~28,},
  url           = {https://blog.github.com/news-insights/octoverse/octoverse-commits-pushes-reach-new-highs-in-2026-as-developers-build-with-agents/}
}

@misc{githubcopilotcli,
  author        = {{GitHub}},
  title         = {{GitHub Copilot CLI}},
  howpublished  = {Version 1.0.123},
  version       = {1.0.123},
  year          = {2026},
  month         = {December~8,},
  url           = {https://github.com/github/copilot-cli/releases/tag/v1.0.123}
}

@article{he2026archer,
  author        = {Xuning He and
                   Qingyuan Shi and
                   Zinan Sheng and
                   Yongding Tao and
                   Huanyu Liu and
                   Ge Li and
                   Xue Jiang and
                   Yihong Dong},
  title         = {{Archer: Adaptive Reuse of Cached Hidden States for Efficient Rollback in Diffusion Language Models}},
  journal       = {CoRR},
  volume        = {abs/2608.08086},
  year          = {2026},
  archivePrefix = {arXiv},
  eprint        = {2608.08086}
}

@article{he2026astc,
  author        = {Xuning He and
                   Kai Fan and
                   Runyu Zhang and
                   Binghuan Wang and
                   Yuxiang Zhang and
                   Xue Jiang and
                   Yihong Dong},
  title         = {{In-Model Context Compression with Agentic Soft Tokens for Long-Horizon LLM Agents}},
  journal       = {CoRR},
  volume        = {abs/2610.41291},
  year          = {2026},
  archivePrefix = {arXiv},
  eprint        = {2610.41291}
}

@article{he2026rider,
  author        = {Xuning He and Qingyuan Shi and Binghuan Wang and Yu Wu and Xue Jiang and Yihong Dong},
  title         = {{Rider: Effective Acceleration of Rollback-Capable Diffusion Language Models}},
  journal       = {CoRR},
  volume        = {abs/2612.07680},
  year          = {2026},
  archivePrefix = {arXiv},
  eprint        = {2612.07680}
}

@inproceedings{hu2026contextcrbench,
  author        = {Ruida Hu and
                   Xinchen Wang and
                   Xin-Cheng Wen and
                   Zhao Zhang and
                   Bo Jiang and
                   Pengfei Gao and
                   Chao Peng and
                   Cuiyun Gao},
  title         = {{Benchmarking LLMs for Fine-Grained Code Review with Enriched Context in Practice}},
  booktitle     = {SIGSOFT FSE Companion},
  pages         = {620--631},
  year          = {2026}
}

@article{kumar2026sweprbench,
  author        = {Deepak Kumar},
  title         = {{SWE-PRBench: Benchmarking AI Code Review Quality Against Pull Request Feedback}},
  journal       = {CoRR},
  volume        = {abs/2603.26130},
  year          = {2026},
  archivePrefix = {arXiv},
  eprint        = {2603.26130}
}

@inproceedings{li2022codereviewer,
  author        = {Zhiyu Li and
                   Shuai Lu and
                   Daya Guo and
                   Nan Duan and
                   Shailesh Jannu and
                   Grant Jenks and
                   Deep Majumder and
                   Jared Green and
                   Alexey Svyatkovskiy and
                   Shengyu Fu and
                   Neel Sundaresan},
  title         = {{Automating code review activities by large-scale pre-training}},
  booktitle     = {ESEC/SIGSOFT FSE},
  pages         = {1035--1047},
  year          = {2022}
}

@article{li2026opencodereview,
  author        = {Zhengfeng Li and
                   Lei Zhang and
                   Xianwei Wu and
                   Zhengqi Zhuang and
                   Yingjie Xu and
                   Boge Wang and
                   Shaofei Zhu and
                   Chuan Wang and
                   Peng Zhao and
                   Xinyu Zheng and
                   Guoping Rong},
  title         = {{OpenCodeReview: Determinism over Non-Determinism for Cost-Effective Agent-Based Code Review}},
  journal       = {CoRR},
  volume        = {abs/2608.09290},
  year          = {2026},
  archivePrefix = {arXiv},
  eprint        = {2608.09290}
}

@article{li2026revagent,
  author        = {Shuochuan Li and
                   Dong Wang and
                   Patanamon Thongtanunam and
                   Zan Wang and
                   Jiuqiao Yu and
                   Junjie Chen},
  title         = {{Issue-Oriented Agent-Based Framework for Automated Review Comment Generation}},
  journal       = {ACM Trans. Softw. Eng. Methodol.},
  volume        = {35},
  number        = {11},
  pages         = {1--27},
  year          = {2026}
}

@article{li2026singleagent,
  author        = {Jiawei Li and Hoa Khanh Dam and Iftekhar Ahmed},
  title         = {{When Single Agent Is Enough: Rethinking Multi-Agent Systems for Automated Code Review}},
  journal       = {CoRR},
  volume        = {abs/2611.23283},
  year          = {2026},
  archivePrefix = {arXiv},
  eprint        = {2611.23283}
}

@article{liu2024lostmiddle,
  author        = {Nelson F. Liu and
                   Kevin Lin and
                   John Hewitt and
                   Ashwin Paranjape and
                   Michele Bevilacqua and
                   Fabio Petroni and
                   Percy Liang},
  title         = {{Lost in the Middle: How Language Models Use Long Contexts}},
  journal       = {Trans. Assoc. Comput. Linguistics},
  volume        = {12},
  pages         = {157--173},
  year          = {2024}
}

@inproceedings{lu2025defectreview,
  author        = {Junyi Lu and
                   Lili Jiang and
                   Xiaojia Li and
                   Jianbing Fang and
                   Fengjun Zhang and
                   Li Yang and
                   Chun Zuo},
  title         = {{Towards Practical Defect-Focused Automated Code Review}},
  booktitle     = {ICML},
  pages         = {40505--40536},
  year          = {2025}
}

@misc{moonshotkimik31pro,
  author        = {{Moonshot AI}},
  title         = {{Kimi K3.1 Pro}},
  year          = {2026},
  url           = {https://huggingface.co/moonshotai/Kimi-K3.1-Pro},
  urldate       = {2026-12-16},
  note          = {Accessed: 2026-12-16}
}

@article{newman2026levelup,
  author        = {Kaia Newman and Christian Bird and Jenna Butler and Emerson Murphy-Hill},
  title         = {{Level Up! AI-Driven Challenges and Adaptations to Code Review Practices}},
  journal       = {CoRR},
  volume        = {abs/2611.18939},
  year          = {2026},
  archivePrefix = {arXiv},
  eprint        = {2611.18939}
}

@misc{openai2026gpt63astra,
  author        = {{OpenAI}},
  title         = {{GPT-6.3 Astra System Card}},
  year          = {2026},
  month         = {December~11,},
  url           = {https://deploymentsafety.openai.com/gpt-6-3-astra}
}

@misc{openaicodex,
  author        = {{OpenAI}},
  title         = {{Codex CLI}},
  howpublished  = {Version 0.140.0},
  version       = {0.140.0},
  year          = {2026},
  month         = {June~15,},
  url           = {https://github.com/openai/codex/releases/tag/rust-v0.140.0}
}

@article{peng2023developer,
  author        = {Sida Peng and Eirini Kalliamvakou and Peter Cihon and Mert Demirer},
  title         = {{The Impact of AI on Developer Productivity: Evidence from GitHub Copilot}},
  journal       = {CoRR},
  volume        = {abs/2302.06590},
  year          = {2023},
  archivePrefix = {arXiv},
  eprint        = {2302.06590}
}

@article{ren2025hydra,
  author        = {Xiaoxue Ren and Chaoqun Dai and Qiao Huang and Ye Wang and Chao Liu and Bo Jiang},
  title         = {{Hydra-Reviewer: A Holistic Multi-Agent System for Automatic Code Review Comment Generation}},
  journal       = {IEEE Trans. Software Eng.},
  volume        = {51},
  number        = {12},
  pages         = {3540--3557},
  year          = {2025}
}

@inproceedings{sadowski2018modern,
  author        = {Caitlin Sadowski and
                   Emma S{\"o}derberg and
                   Luke Church and
                   Michal Sipko and
                   Alberto Bacchelli},
  title         = {{Modern Code Review: A Case Study at Google}},
  booktitle     = {SEIP@ICSE},
  pages         = {181--190},
  year          = {2018}
}

@inproceedings{shi2023distracted,
  author        = {Freda Shi and
                   Xinyun Chen and
                   Kanishka Misra and
                   Nathan Scales and
                   David Dohan and
                   Ed H. Chi and
                   Nathanael Sch{\"a}rli and
                   Denny Zhou},
  title         = {{Large Language Models Can Be Easily Distracted by Irrelevant Context}},
  booktitle     = {ICML},
  pages         = {31210--31227},
  year          = {2023}
}

@inproceedings{tang2024codeagent,
  author        = {Xunzhu Tang and
                   Kisub Kim and
                   Yewei Song and
                   Cedric Lothritz and
                   Bei Li and
                   Saad Ezzini and
                   Haoye Tian and
                   Jacques Klein and
                   Tegawend{\'e} F. Bissyand{\'e}},
  title         = {{CodeAgent: Autonomous Communicative Agents for Code Review}},
  booktitle     = {EMNLP},
  pages         = {11279--11313},
  year          = {2024}
}

@inproceedings{tantithamthavorn2026hallujudge,
  author        = {Kla Tantithamthavorn and
                   Hong Yi Lin and
                   Patanamon Thongtanunam and
                   Wachiraphan Charoenwet and
                   Minwoo Jeong and
                   Ming Wu},
  title         = {{HalluJudge: A Reference-Free Hallucination Detection for Context Misalignment in Code Review Automation}},
  booktitle     = {SIGSOFT FSE Companion},
  pages         = {632--643},
  year          = {2026}
}

@inproceedings{tantithamthavorn2026rovodev,
  author        = {Kla Tantithamthavorn and
                   Yaotian Zou and
                   Andy Wong and
                   Michael Gupta and
                   Zhe Wang and
                   Mike Buller and
                   Ryan Jiang and
                   Matthew Watson and
                   Minwoo Jeong and
                   Kun Chen and
                   Ming Wu},
  title         = {{RovoDev Code Reviewer: A Large-Scale Online Evaluation of LLM-based Code Review Automation at Atlassian}},
  booktitle     = {SEIP@ICSE},
  pages         = {34--45},
  year          = {2026}
}

@inproceedings{tufano2022pretrained,
  author        = {Rosalia Tufano and
                   Simone Masiero and
                   Antonio Mastropaolo and
                   Luca Pascarella and
                   Denys Poshyvanyk and
                   Gabriele Bavota},
  title         = {{Using Pre-Trained Models to Boost Code Review Automation}},
  booktitle     = {ICSE},
  pages         = {2291--2302},
  year          = {2022}
}

@inproceedings{vijayvergiya2024autocommenter,
  author        = {Manushree Vijayvergiya and
                   Ma{\l}gorzata Salawa and
                   Ivan Budiseli{\'c} and
                   Dan Zheng and
                   Pascal Lamblin and
                   Marko Ivankovi{\'c} and
                   Juanjo Carin and
                   Mateusz Lewko and
                   Jovan Andonov and
                   Goran Petrovi{\'c} and
                   Daniel Tarlow and
                   Petros Maniatis and
                   Ren{\'e} Just},
  title         = {{AI-Assisted Assessment of Coding Practices in Modern Code Review}},
  booktitle     = {AIware},
  pages         = {85--93},
  year          = {2024}
}

@article{wang2026legoreview,
  author        = {Ruoyu Wang and
                   Jierun Chen and
                   Yuxin Jiang and
                   Chaofan Tao and
                   Shaowei Wang and
                   Sidi Yang and
                   Conghao Xiong and
                   Yiming Du and
                   Tiezheng Yu and
                   Kim-Hui Yap and
                   Lifeng Shang and
                   Xiao-Hui Li and
                   Haoli Bai},
  title         = {{LegoReview: Scaling Code Review Data with Verification from Pull Request Histories}},
  journal       = {CoRR},
  volume        = {abs/2612.00862},
  year          = {2026},
  archivePrefix = {arXiv},
  eprint        = {2612.00862}
}

@article{yang2026reviewagents,
  author        = {Chenyang Yang and
                   Hao He and
                   Ti-Chung Cheng and
                   Jenna Butler and
                   Emerson Murphy-Hill and
                   Carmen Badea and
                   Christian Bird},
  title         = {{(When) Should a Software Factory Be Lights-Off? Benchmarking Code Review Agents on Bug Detection}},
  journal       = {CoRR},
  volume        = {abs/2610.13668},
  year          = {2026},
  archivePrefix = {arXiv},
  eprint        = {2610.13668}
}

@article{yang2026roadmap,
  author        = {Zezhou Yang and
                   Cuiyun Gao and
                   Zhaoqiang Guo and
                   Zhenhao Li and
                   Kui Liu and
                   Xin Xia and
                   Yuming Zhou},
  title         = {{A Roadmap for Modern Code Review: Challenges and Opportunities}},
  journal       = {ACM Trans. Softw. Eng. Methodol.},
  volume        = {35},
  number        = {9},
  pages         = {271:1--271:42},
  year          = {2026}
}

@inproceedings{yao2023react,
  author        = {Shunyu Yao and
                   Jeffrey Zhao and
                   Dian Yu and
                   Nan Du and
                   Izhak Shafran and
                   Karthik Narasimhan and
                   Yuan Cao},
  title         = {{ReAct: Synergizing Reasoning and Acting in Language Models}},
  booktitle     = {ICLR},
  year          = {2023}
}

@article{zeng2026swrbench,
  author        = {Zhengran Zeng and
                   Ruikai Shi and
                   Keke Han and
                   Yixin Li and
                   Kaicheng Sun and
                   Yidong Wang and
                   Zhuohao Yu and
                   Rui Xie and
                   Wei Ye and
                   Shikun Zhang},
  title         = {{SWR-Bench: Assessing LLM Performance in Real-World Code Review Comment Generation}},
  journal       = {Proc. ACM Softw. Eng.},
  volume        = {3},
  number        = {FSE},
  pages         = {3093--3115},
  year          = {2026}
}

@inproceedings{zhang2025laura,
  author        = {Yuxin Zhang and Yuxia Zhang and Zeyu Sun and Yanjie Jiang and Hui Liu},
  title         = {{LAURA: Enhancing Code Review Generation with Context-Enriched Retrieval-Augmented LLM}},
  booktitle     = {ASE},
  pages         = {2983--2995},
  year          = {2025}
}

@article{zhang2026aacrbench,
  author        = {Lei Zhang and
                   Yongda Yu and
                   Minghui Yu and
                   Xinxin Guo and
                   Zhengqi Zhuang and
                   Guoping Rong and
                   Dong Shao and
                   Haifeng Shen and
                   Hongyu Kuang and
                   Zhengfeng Li and
                   Boge Wang and
                   Guoan Zhang and
                   Bangyu Xiang and
                   Xiaobin Xu},
  title         = {{AACR-Bench: Evaluating Automatic Code Review with Holistic Repository-Level Context}},
  journal       = {CoRR},
  volume        = {abs/2601.19494},
  year          = {2026},
  archivePrefix = {arXiv},
  eprint        = {2601.19494}
}

\printappendixcontents
\startpaperappendices
\section{Worked Example and Proofs for the Theoretical Analysis}
\label{app:theoretical-proofs}

\begingroup
\setlength{\columnsep}{13bp}
\setlength{\intextsep}{0bp}
\begin{wrapfigure}[22]{r}{0.50\textwidth}
  \centering
  \captionsetup{skip=5bp}
  \includegraphics[width=\linewidth]{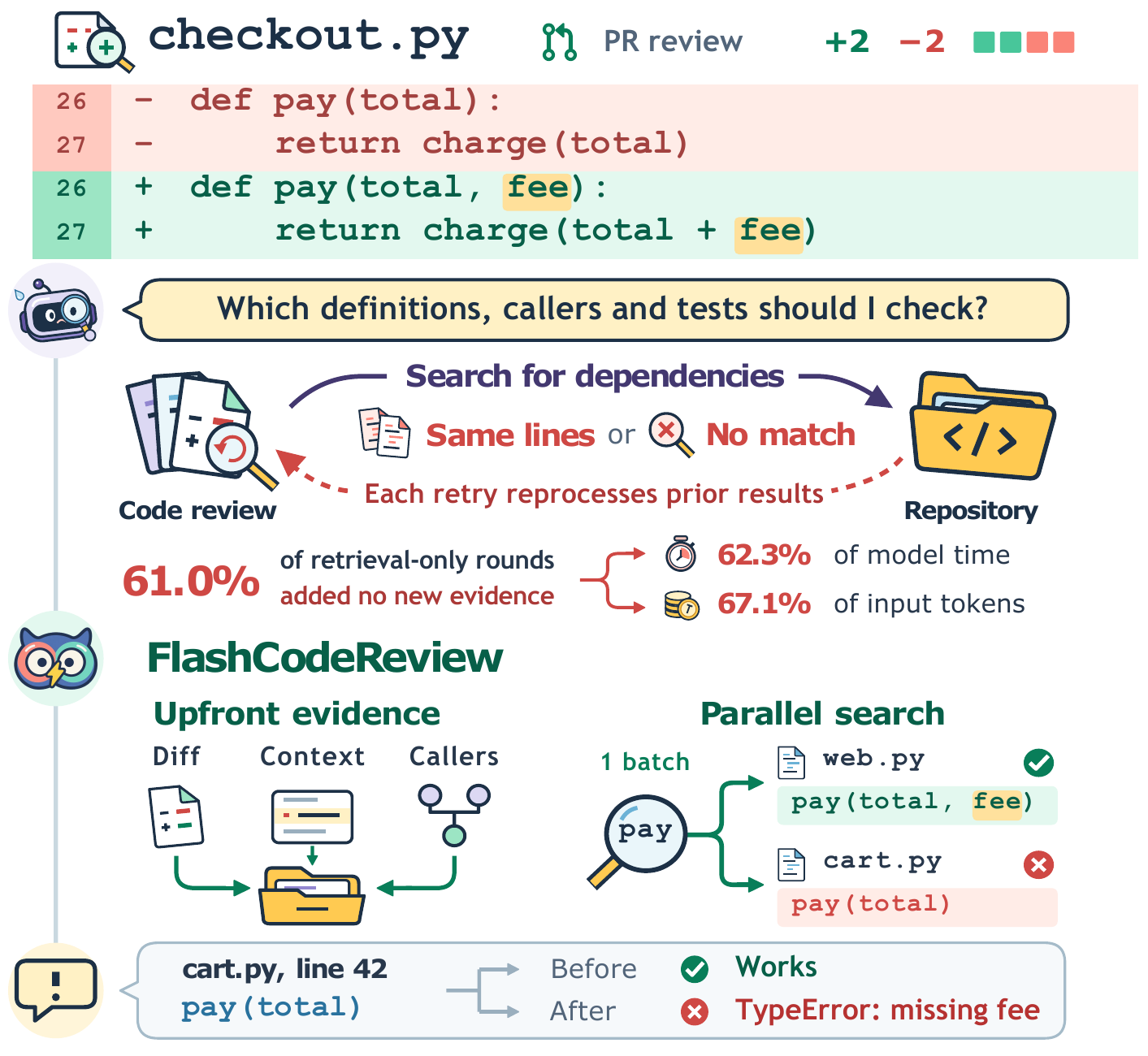}
  \caption{Tracing a signature change to a caller. FlashCodeReview can request both call sites together and check each against the new signature. The percentages summarize OpenCodeReview traces on AACR-Bench~v2 (Appendix~\ref{app:retrieval-progress}).}
  \label{fig:checkout-evidence}
\end{wrapfigure}
The change to \texttt{checkout.py} in Figure~\ref{fig:checkout-evidence} makes \texttt{fee} a required argument of \texttt{pay}. Consider a cart checkout that reaches line~42 of \texttt{cart.py} in both revisions. Does the new signature break the call on that line?

\noindent\textbf{Which code resolves the question?}\enspace
Suppose the initial evidence includes the diff and the call in \texttt{web.py}. This caller supplies both arguments. The cart could call \texttt{pay(total)} or \texttt{charge(total)} directly. Both versions agree with the evidence. Only the first call depends on the signature of \texttt{pay}.

Line~42 shows the unchanged call \texttt{pay(total)}. In both revisions, \texttt{pay} resolves to the function in \texttt{checkout.py}. The old signature accepts the call. Python now raises a \mbox{\texttt{TypeError}} before the function body runs.

\noindent\textbf{What does a second perspective add?}\enspace
A reviewer checking the calculation of \texttt{total + fee} may overlook the failure even with line~42 in view. The Scenario Agent follows the same cart checkout through both revisions and can see that execution never reaches the addition.

\noindent\textbf{When does retrieval help?}\enspace
If the initial evidence already includes line~42, the reviewer can verify the regression in a single pass. If both call sites are missing, the agent can request them together using the symbol in the diff. Finding either caller requires no information from the other.
\par
\endgroup

\subsection{Proof of Lemma~\ref*{lem:evidence-sufficiency} (Evidence Sufficiency)}
\label{app:evidence-sufficiency}

Fix the group diff $\Delta_i$, requirements, execution assumptions, and other background supplied to the reviewer. Let $\Omega$ contain all pairs of repository snapshots consistent with this background, including the actual pair $S=(S^-,S^+)$. Write $f_u(S')$ for the indicator that the change introduces $u$ in pair $S'$. For a regression, $f_u(S')=1$ if the old behavior satisfies $K(s)$ and the new behavior violates it under the same scenario $s$, and $f_u(S')=0$ otherwise. Equation~\eqref{eq:behavioral-regression} gives the Scenario Agent's estimate of this behavior.

Let $X$ be a finite set of spans identified by revision, path, and line range. We split overlapping windows at their boundaries. Write $S(x)$ for the contents of $x$, with a distinct value for absence. Observing the spans $E\subseteq X$ leaves
\begin{equation}
\label{eq:compatible-repositories}
\Omega(E)=\{S'\in\Omega:S'(x)=S(x)\text{ for all }x\in E\}.
\end{equation}

Evidence suffices to verify $u$ when the change introduces $u$ in every pair in $\Omega(E)$.

\begin{proof}
For an actual regression $u$, let $D(S')=\{x\in X:S'(x)\ne S(x)\}$. If $E$ misses $D(S')$ for some $S'$ with $f_u(S')=0$, the reviewer sees identical code in two cases that require opposite answers. Conversely, if $E$ intersects every such $D(S')$, all pairs in $\Omega(E)$ exhibit the regression. The observed code then suffices to verify $u$.
\end{proof}

\paragraph{From a sequence of reads to a single pass.}
Suppose a reviewer selects each span using only the fixed background and the contents of previous spans. Fix any random choices and let $E$ collect the spans read. Every pair in $\Omega(E)$ gives the same sequence. The first choice is fixed and identical replies lead to identical choices, including when to stop. The same spans gathered up front therefore suffice for every verdict justified by this sequence.
\clearpage
\subsection{Proof of Lemma~\ref*{lem:reasoning-breadth} (Breadth-First Reasoning)}
\label{app:reasoning-breadth}

\paragraph{Two ways to miss an issue.}
For a change group, fix a finite set $\mathcal U$ of distinct issues introduced by the change. Let $\mathcal V(E)$ contain those verifiable from the shared initial evidence by Lemma~\ref{lem:evidence-sufficiency}. Let $F_A$ contain the issues that review $A$ identifies and substantiates from $E$, before PR-level synthesis. Since $F_A\subseteq\mathcal V(E)$, the issues missed by the first general review $G_1$ fall into two disjoint sets,
\begin{equation}
\label{eq:missed-issues}
\mathcal U\setminus F_{G_1}
=\underbrace{\mathcal U\setminus\mathcal V(E)}_{\text{insufficient evidence}}
\;\dot\cup\;
\underbrace{\mathcal V(E)\setminus F_{G_1}}_{\text{verifiable but missed}}.
\end{equation}
In Figure~\ref{fig:checkout-evidence}, the cart regression falls in the first set when the reviewer sees only the diff and the web call. It falls in the second if the reviewer also sees the cart call but overlooks the mismatch. The round in which a reviewer first reports an issue can be the same in both cases.

\paragraph{Comparing two ways to review the same evidence.}
Hold the repository, evidence, model, and output budget fixed. Write $G_2$ for a fresh run of the general review and $S_1$ for a scenario review. Let $p_G(u)$ and $p_S(u)$ denote the probabilities that $u$ belongs to the respective sets of supported findings. These probabilities are zero outside $\mathcal V(E)$. Both general reviews use the same prompt and have the same probabilities $p_G(u)$. The draws for different reviews are independent given the fixed input. Findings within a review may be dependent.

\begin{proof}
The second review $A$ adds $u$ precisely when $G_1$ misses it and $A$ finds it. For $A\in\{G_2,S_1\}$ let $p_A(u)$ be $p_G(u)$ or $p_S(u)$, respectively. Summing the probabilities of these events gives
\begin{equation}
\label{eq:additional-findings}
\mathrm{E}\,|F_A\setminus F_{G_1}|
=\sum_{u\in\mathcal U}\Pr(u\notin F_{G_1},\,u\in F_A)
=\sum_{u\in\mathcal U}(1-p_G(u))p_A(u).
\end{equation}
Each pair starts with the same $F_{G_1}$. Subtracting the gain for $G_2$ from that for $S_1$ gives Equation~\eqref{eq:reasoning-breadth}.
\end{proof}

\paragraph{When does a second perspective help?}
Consider two issues, an implementation error and a regression. Suppose the General Agent identifies them with probabilities $(0.9,0.1)$ and the Scenario Agent with $(0.1,0.7)$. The Scenario Agent finds fewer issues on average in isolation, yet adds $0.1\cdot0.1+0.9\cdot0.7=0.64$ issues after $G_1$, compared with $0.18$ for $G_2$. The gain on the regression outweighs the loss on the implementation error.

More generally, let $C(A,B)$ be the expected number of distinct issues found by two independent reviews with perspectives $A,B\in\{G,S\}$. By Equation~\eqref{eq:additional-findings}, each issue contributes $p_A+p_B-p_Ap_B$ to $C(A,B)$. Expanding the three pairs and collecting terms gives
\begin{equation}
\label{eq:complementary-perspectives}
C(G,S)-\tfrac12\bigl(C(G,G)+C(S,S)\bigr)
=\tfrac12\sum_{u\in\mathcal U}\bigl(p_G(u)-p_S(u)\bigr)^2 .
\end{equation}
When the agents have different detection probabilities for even one issue, using each perspective once yields more distinct issues in expectation than choosing one perspective uniformly at random and using it twice. To compare against two general reviews, Equation~\eqref{eq:reasoning-breadth} weights each difference by the chance that $G_1$ misses that issue.

\paragraph{Paired reviews.}
The first equality in Equation~\eqref{eq:additional-findings} holds for any joint distribution of the reviews. For dependent reviews, replace $p_A(u)$ in the last expression by $\Pr(u\in F_A\mid u\notin F_{G_1})$ for each issue with $p_G(u)<1$. An issue always found by $G_1$ contributes zero.

\paragraph{From issues to PRs.}
Appendix~\ref{sec:scenario-agent-effect} counts PRs with at least one additional root cause confirmed by both judging rounds. The agents receive the same initial evidence, and the judges can consult both revisions and tests. At three comments per group, 20 PRs qualify only for the Scenario Agent, three only for the second general review, and three for both. The paired difference is $100(20-3)/151\approx 11.3$ percentage points. This comparison counts each qualifying PR once, regardless of how many new issues it contains.
\clearpage
\subsection{Proof of Lemma~\ref*{lem:joint-evidence} (Joint Access)}
\label{app:joint-evidence}

\paragraph{What fits in a single request?}
Consider a reviewer checking a fixed issue $u$ across requests that include the same change and background information. Let $\mathcal R_u$ contain all inclusion-minimal sets of spans sufficient to verify $u$ under Lemma~\ref{lem:evidence-sufficiency}. Since $X$ is finite, every sufficient set contains at least one member of $\mathcal R_u$. For example, a reviewer may establish the contract a caller relies on by inspecting either an interface declaration or the implementation.

Each request $q$ supplies a subset $X_q$ of the spans in $X$. To study how priorities affect joint access~\citep{shi2023distracted,liu2024lostmiddle}, we take the spans in a fixed priority order for each request. In this model, the reviewer has access to the longest prefix that fits a finite budget $K\ge0$. The budget $B_i$ in Equation~\eqref{eq:initial-evidence} determines which source windows enter the prompt. Here $K$ governs which of those spans the reviewer can examine together.

\begin{proof}
With unit costs, request $q$ makes precisely the spans with $r_q(x)\le K$ accessible. A nonempty $R\in\mathcal R_u$ fits exactly when its last span has rank at most $K$. Minimizing over all sufficient sets in each request and then over requests gives Equation~\eqref{eq:theory-evidence-threshold}. A missing span has infinite rank. We use $\min\emptyset=\infty$ and take the cost of the empty set to be zero, as when the diff alone suffices.
\end{proof}

\paragraph{How much context does a check require?}
Give each span a positive cost $w(x)$ and write $w(Y)=\sum_{x\in Y}w(x)$. Let $\rho_q(x)$ be the cost through $x$ in the priority order, or $\infty$ if $x$ is absent. Write $\Omega_u^-=\{S'\in\Omega:f_u(S')=0\}$. The smallest budget that suffices in request $q$ has two equivalent forms,
\begin{equation}
\label{eq:alternatives}
L_q(u)=\min_{R\in\mathcal R_u}\max_{x\in R}\rho_q(x)
      =\max_{S'\in\Omega_u^-}\min_{x\in D(S')}\rho_q(x).
\end{equation}
The first expression gives the cost of reaching a complete set of evidence. The second gives the cost of ruling out the last alternative in which the regression does not occur. Indeed, the prefix at budget $K$ intersects $D(S')$ exactly when its cheapest distinguishing span costs at most $K$ to reach. By Lemma~\ref{lem:evidence-sufficiency}, this must hold for every $S'\in\Omega_u^-$. Both expressions therefore have the same threshold. We set an empty maximum to zero.

\paragraph{What changes when files are grouped?}
For a nonempty $R\in\mathcal R_u$ with $R\subseteq X_q$, let $P_q(R)$ be the spans outside $R$ that precede its last member. The prefix through that member costs exactly $w(R)+w(P_q(R))$. For a second request $q'$ retaining $R$ and preserving the cost of every common span, the change in the budget needed to see this evidence is
\begin{equation}
\label{eq:priority-change}
\max_{x\in R}\rho_{q'}(x)-\max_{x\in R}\rho_q(x)
=w\bigl(P_{q'}(R)\setminus P_q(R)\bigr)-w\bigl(P_q(R)\setminus P_{q'}(R)\bigr).
\end{equation}
Grouping can bring a missing caller into the request or move it ahead of unrelated code. Removing spans after the last required span leaves this threshold unchanged if the remaining order is preserved.

\paragraph{Why measure joint access?}
Consider a System Graph with a single evidence path $a\to b\to c$. Suppose a guard, a call, and a definition occupy one line each and all three are needed to establish the regression. Lines $d,e,f$ lie outside the graph. Each triple below represents one request assigned to the relevant file, with $K=3$.
\[
\begin{array}{l@{\qquad}cccc}
\text{Review 1} & abd & ace & bcf & def\\
\text{Review 2} & abc & ade & bdf & cef
\end{array}
\]
Both reviews cover all three lines and both edges. Every line occurs twice and every pair occurs once except $af,be,cd$, which never occur. Only Review~2 presents the whole path in one request. Appendix~\ref{app:graph-coverage} accordingly checks all lines of an annotated path in the same request, separately from the line coverage in Figure~\ref{fig:evidence-coverage}(b).
\clearpage
\subsection{Which Evidence Should Reviewers Gather Together?}
\label{app:evidence-deadlines}

\paragraph{How much does the order matter?}
Consider an issue $u$ that the fixed background leaves unresolved and a request $q$ that supplies enough evidence to verify it. The order of the spans may be only partly specified. For example, local windows may precede symbol matches, with no order given within either group. Write $\preceq$ for this partial order and let $\sigma$ range over its linear extensions. Denote the corresponding threshold in Equation~\eqref{eq:alternatives} by $L_{q,\sigma}(u)$.

For $R\subseteq X_q$, let $\downarrow R$ include $R$ and all its predecessors. For each $S'\in\Omega_u^-$, write $D_q(S')=D(S')\cap X_q$ for the spans that distinguish $S'$ in this request. Let $\uparrow D$ include $D$ and all its successors, and let $\operatorname{Min}(D)$ contain the members of $D$ with no predecessor in $D$. The smallest and largest budgets required across admissible orders are
\begin{align}
\min_\sigma L_{q,\sigma}(u)
  &=\min_{R\in\mathcal R_u,\,R\subseteq X_q} w(\downarrow R),
  \label{eq:partial-orders}\\
\max_\sigma L_{q,\sigma}(u)
  &=\max_{S'\in\Omega_u^-}
  \left[w\bigl(X_q\setminus{\uparrow D_q(S')}\bigr)
       +\max_{x\in\operatorname{Min}(D_q(S'))}w(x)\right].
  \label{eq:worst-alternatives}
\end{align}

\begin{proof}
A prefix containing $R$ must include all its predecessors. Conversely, $\downarrow R$ contains its own predecessors, so we can put it first. Minimizing over sufficient sets gives Equation~\eqref{eq:partial-orders}.

For the largest budget, fix an alternative $S'$ and put $D=D_q(S')$. Since the request suffices, $D$ is nonempty. Before the first member of $D$, no successor of a member of $D$ can occur. The prefix up to that point therefore lies in $X_q\setminus{\uparrow D}$. The first member of $D$ must be minimal in $D$. This gives the upper bound in Equation~\eqref{eq:worst-alternatives}. To attain it, put $X_q\setminus{\uparrow D}$ first, then a heaviest minimal member of $D$. All its predecessors are already present. Finish in any order respecting $\preceq$. Maximizing over $S'$ gives the result by the second expression in Equation~\eqref{eq:alternatives}.
\end{proof}

With unrestricted priorities and $n$ unit-cost spans, the worst case reduces to $n+1-\min_{S'\in\Omega_u^-}|D_q(S')|$. If a single call site is indispensable, it can come last. If any of three spans alone suffices, every alternative differs on all three, so the first $n-2$ spans always suffice.

\paragraph{What can one follow-up batch establish?}
An agent may need the same definition to verify several issues. For a set $J\subseteq\mathcal U$ of issues, let $c_J(E)$ be the fewest additional spans needed to verify all of them while retaining $E$. Then
\begin{equation}
\label{eq:residual-evidence}
c_J(E)=\min_{(R_u)_{u\in J}:\,R_u\in\mathcal R_u}
  \left|\bigcup_{u\in J}(R_u\setminus E)\right|.
\end{equation}
Indeed, every successful batch completes at least one sufficient set per issue. It must contain the union of the missing spans for those choices. Conversely, adding that union completes every chosen set. If two issues both lack the same definition, one span can suffice for both. If each needs a different definition and neither has an alternative, two are necessary.

Let $A$ collect the distinct new spans read by any search, including one that chooses each read based on earlier results. If $|A|\le b$, the newly verifiable issues $J_A=\mathcal V(E\cup A)\setminus\mathcal V(E)$ satisfy
\begin{equation}
\label{eq:budgeted-retrieval}
|J_A|\le\max_{J\subseteq\mathcal U\setminus\mathcal V(E):\,c_J(E)\le b}|J|
\le\bigl|\{u\in\mathcal U:0<c_{\{u\}}(E)\le b\}\bigr|.
\end{equation}
Since $A$ suffices for $J_A$ together with $E$, we have $c_{J_A}(E)\le b$ and hence the first bound. Every member $u$ of a feasible $J$ satisfies $0<c_{\{u\}}(E)\le c_J(E)$, proving the second. To attain the first bound, take a maximizing $J$ and the union in Equation~\eqref{eq:residual-evidence} for a minimizing choice of sets. This counts only the spans that support the findings. Locating them may require further reads. One Git request can return several spans, subject to the remaining token budget (Appendix~\ref{app:method-configuration}).
\clearpage
\subsection{Proof of Lemma~\ref*{lem:retrieval-latency} (Review Time Saved)}
\label{app:retrieval-latency}

\paragraph{From a batch of Git reads to a review report.}
An agent can request the definition of a changed function and a relevant test together when it can specify both before seeing either result. We compare two schedules for the same nonempty batch of reads. The requests, Git snapshots, returned windows, and order in which the agent incorporates them are fixed. The last condition matters when only some of the windows fit the remaining budget (Appendix~\ref{app:method-configuration}).

Represent the review by a finite directed acyclic graph with a common start and finish. Each task $v$ takes $a_v\ge0$ time and starts as soon as all its predecessors finish. Edges encode dependencies and any fixed worker order. The start and finish have zero duration. We treat the batch as one task. All reads are ready at its start, and tasks that depend on it wait for the last result. For a path $\pi$ from start to finish, let $\ell_\pi=\sum_{v\in\pi}a_v$. Each task $v$ finishes $a_v$ time units after its last predecessor finishes. Applying this recurrence in topological order gives $T=\max_\pi\ell_\pi$~\citep{cormen2022algorithms}.

\begin{proof}
With unchanged read durations and no dispatch overhead, the sequential batch takes $W=\sum_j t_j$ and simultaneous reads take $M=\max_j t_j$. Every path through the batch shortens by $g=W-M$. Let $A$ be the original length of the longest such path. All paths bypassing the batch retain their lengths, with maximum $B$ (zero if none). The original and new review times are therefore
\[
T=\max\{A,B\},\qquad T'=\max\{A-g,B\}=\max\{T-g,B\}.
\]
The last equality uses $g\ge0$. Subtracting from $T$ gives $T-T'=\min\{g,T-B\}$, as claimed.
\end{proof}

Suppose both agents start together and PR-level synthesis waits for them. The General Agent takes ten seconds and the Scenario Agent takes nine. Saving three seconds on the General Agent's reads moves the start of synthesis from the tenth second to the ninth. The Scenario Agent now finishes last.

\paragraph{When does the evidence reach the reviewer?}
Let $t_q$ denote the submission time of request $q$ from review start. By Equation~\eqref{eq:alternatives}, the smallest common budget that makes issue $u$ verifiable in some request by time $D$ is
\begin{equation}
\label{eq:evidence-deadline}
K_*(u,D)=\min_{q:\,t_q\le D} L_q(u).
\end{equation}
Indeed, a request must meet both $t_q\le D$ and $L_q(u)\le K$. Earlier reads can therefore make the evidence available sooner even when another pass determines the final report time.

\paragraph{Several batches.}
For a fixed graph, let $a'_v$ be the new task durations, $s_\pi=T-\ell_\pi$ the original slack on path $\pi$, and $g_\pi=\sum_{v\in\pi}(a_v-a'_v)$ its total time saved. The same recurrence gives
\begin{equation}
\label{eq:path-savings}
T-T'=T-\max_\pi(\ell_\pi-g_\pi)=\min_\pi(s_\pi+g_\pi).
\end{equation}
If no task slows down, review time falls exactly when every originally longest path contains a shortened task. Indeed, every shorter path has positive slack, and each longest path has zero slack. For two concurrent passes of ten seconds each, shortening either alone saves nothing. Shortening both by a second saves a second.

\paragraph{Limited concurrency.}
Suppose $p\ge1$ identical, dedicated workers take waiting reads as soon as they are free and run each to completion. With all reads ready at dispatch and no overhead, the batch time $F$ satisfies
\begin{equation}
\label{eq:batch-workers}
\max\{M,W/p\}\le F\le M+(W-M)/p.
\end{equation}
The longest read and the workers' combined capacity give the lower bounds. If the last read to finish starts at $s$ and takes $t$, all workers are busy before $s$. Thus $ps\le W-t$ and $F=s+t\le W/p+(1-1/p)t$, giving the upper bound. When only this batch changes, the review saves $\min\{W-F,T-B\}$.

FlashCodeReview shares Git slots across passes, and one resolver request can involve several Git operations (Table~\ref{tab:method-configuration}). For a shared pool, the elapsed batch time includes any wait for a slot. If the worker order changes, we evaluate the longest path on each schedule separately. The end-to-end comparison in Table~\ref{tab:main-results} also includes differences in model request counts and sizes (Table~\ref{tab:input-token-decomposition}).
\clearpage

\section{Scenario Review Examples}
\label{app:review-demos}

In each example, the Scenario Agent traces a concrete input through both
revisions. Each figure shows the local check and which findings reach the
final report after PR-level synthesis.

\noindent
\begin{minipage}{\linewidth}
\subsection{Empty Environment Variable in node-postgres}
\label{app:demo-node-postgres}

In node-postgres PR~\#3547, \texttt{NODE\_PG\_FORCE\_NATIVE} controls client
selection. The Scenario Agent considers the boundary case where the variable is
set to an empty string. The old presence check selects the native client.
The new truthiness check treats the empty string as false and selects the
JavaScript client. The entry-point test in Figure~\ref{fig:demo-node-postgres}
confirms this switch with stubbed client constructors. The repeated general
review recovers the finding during PR-level synthesis.

\medskip
\captionsetup{type=figure}
{\centering
  \includegraphics[width=0.9\linewidth]{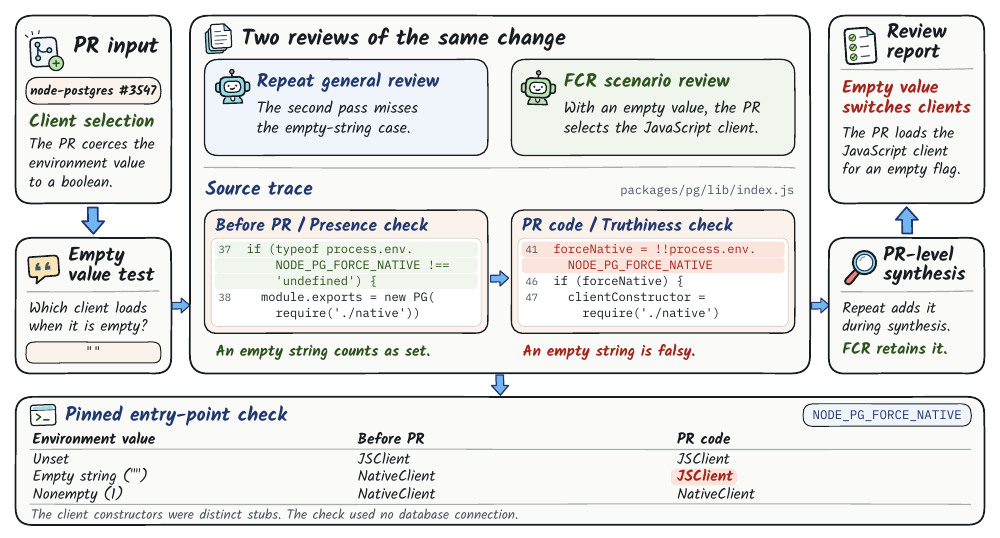}\par}
\caption{Client selection for an empty environment variable in
  node-postgres PR~\#3547.}
\label{fig:demo-node-postgres}
\end{minipage}
\par

\noindent
\begin{minipage}{\linewidth}
\subsection{Missing Pitch Setting in Pipecat}
\label{app:demo-pipecat}

Pipecat PR~\#2819 adds Sarvam's \texttt{bulbul:v3} text-to-speech model. The
Scenario Agent traces a v3 request to the shared payload builder. The builder
reads \texttt{pitch}, which the v3 settings omit, so it raises \texttt{KeyError}
before sending the request. In the local check, omitting absent fields lets
v3 reach the intercepted HTTP call and preserves the v2 payload
(Figure~\ref{fig:demo-pipecat}). The repeat general review flags the missing quote
in the usage example. FlashCodeReview retains the request failure in its final report.

\medskip
\captionsetup{type=figure}
{\centering
  \includegraphics[width=0.9\linewidth]{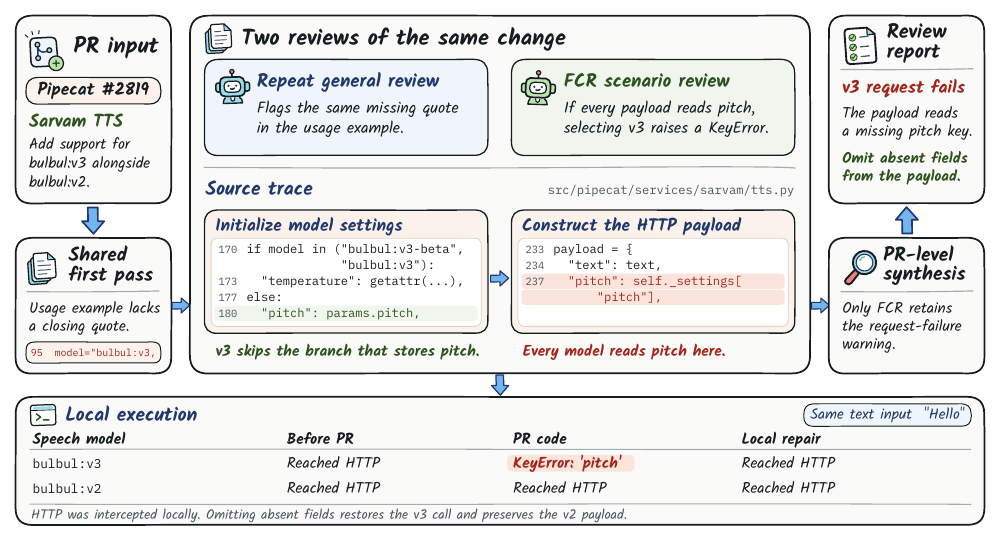}\par}
\caption{Tracing a missing \texttt{pitch} setting in
  Pipecat PR~\#2819.}
\label{fig:demo-pipecat}
\end{minipage}
\par

\clearpage
\section{Does Retrieval Yield Less New Evidence in Later Rounds?}
\label{app:retrieval-progress}

Section~\ref{sec:repeated-retrieval} shows that OpenCodeReview spends a growing share of model time on zero-progress rounds. We examine whether these rounds simply repeat earlier tool calls and whether the trend persists when we follow the same review groups over time.

\begin{figure}[!htbp]
  \centering
  \includegraphics[width=\linewidth]{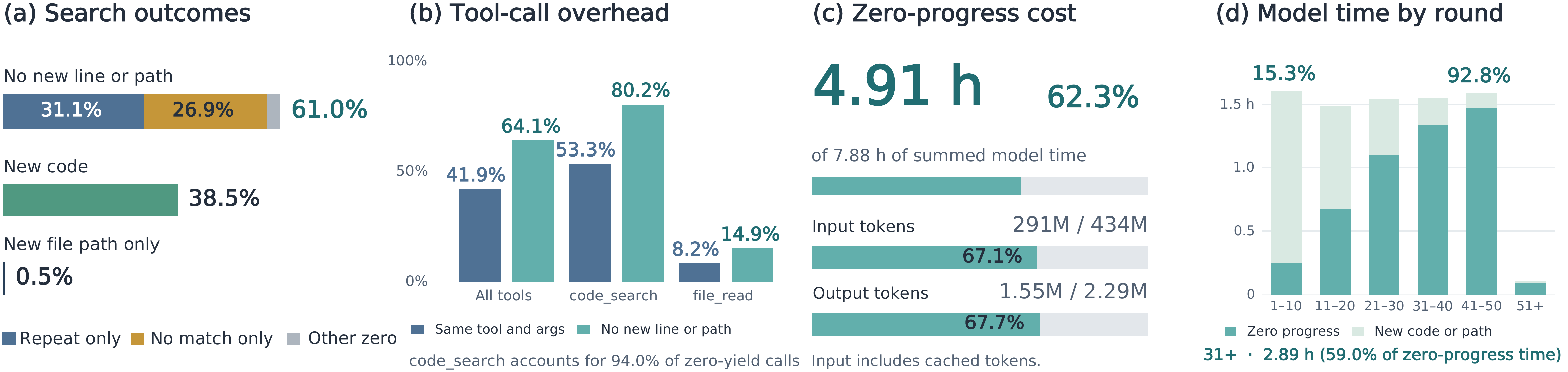}
  \caption{OpenCodeReview on AACR-Bench v2. Panel (a) classifies retrieval-only rounds. Panel (b) shows how often calls repeat a request or yield no new evidence. A call can meet both criteria. Panels (c) and (d) show the cost of zero-progress rounds overall and by round index.}
  \label{fig:retrieval-progress}
\end{figure}

\paragraph{Trace analysis.}
We analyzed 25,431 retrieval calls from OpenCodeReview~\citep{li2026opencodereview} across 151 PRs on AACR-Bench~v2~\citep{zhang2026aacrbench}.
We numbered model requests within each review group and retained the 18,916 rounds that invoked only retrieval tools.
We classified a round as a \emph{zero-progress round} if none of its calls returned a new nonblank source line or a new file path for the group.
Of the 11,533 zero-progress rounds (61.0\%), 5,890 returned only previously seen code. In another 5,085, every search found no matches. The remaining 558 combined these outcomes or yielded no new evidence for other reasons.

\paragraph{Do repeated requests explain the result?}
For each call, we checked whether it yielded new evidence and whether the group had previously used the same tool with the same arguments.
Of the 16,292 calls that yielded no new evidence, 15,311 (94.0\%) used \texttt{code\_search} (Figure~\ref{fig:retrieval-progress}(b)).
Of the 8,918 calls to this tool with arguments unseen in earlier rounds, 5,151 (57.8\%) still yielded no new evidence. An exact duplicate filter would miss these calls.

\paragraph{Model time and token use.}
We summed the durations of the model requests that initiated retrieval, counting each request once even if it issued multiple calls. Because requests can overlap, their summed duration can exceed elapsed review time.
Zero-progress rounds accounted for 4.91 of 7.88 model hours, 67.1\% of input tokens including cached tokens, and 67.7\% of output tokens. Rounds 31 onward accounted for 2.89 hours, or 59.0\% of all model time spent on zero-progress rounds.

\begin{table}[!htbp]
  \centering
  \caption{Zero-progress shares for the same 363 review groups in each interval. Round share weights each retrieval-only round equally. Time share weights each round by its model request duration.}
  \label{tab:retrieval-progress}
  \small
  \setlength{\tabcolsep}{3pt}
  \begin{tabular*}{\linewidth}{@{\extracolsep{\fill}}lrrrr@{}}
    \toprule
    Round indices & Retrieval-only rounds & Zero-progress rounds & Round share & Time share \\
    \midrule
    1--10  & 3,586 & 560   & 15.6\% & 15.0\% \\
    11--20 & 3,619 & 1,635 & 45.2\% & 45.0\% \\
    21--30 & 3,629 & 2,509 & 69.1\% & 71.3\% \\
    31--40 & 3,628 & 3,065 & 84.5\% & 85.8\% \\
    41--50 & 3,629 & 3,329 & 91.7\% & 92.8\% \\
    \bottomrule
  \end{tabular*}
\end{table}

\paragraph{Comparison within review groups.}
Figure~\ref{fig:retrieval-progress}(d) includes fewer groups in later rounds.
For Table~\ref{tab:retrieval-progress}, we kept the 363 of 417 groups with retrieval-only rounds in all five intervals through round 50.
The share of zero-progress rounds rose from 15.6\% to 91.7\%.
Comparing rounds 41--50 with rounds 1--10 within each group, we found that the share rose in 353 groups (97.2\%), stayed the same in five, and fell in five.
The decline in retrieval yield persists when we hold the groups fixed. This supports reserving follow-up retrieval for specific gaps in the initial evidence.

\clearpage
\section{The Scenario Agent as the Sole Group Reviewer}
\label{app:scenario-only}

We tested whether FlashCodeReview could identify defects using only the Scenario Agent for group review.
On AACR-Bench~v2~\citep{zhang2026aacrbench}, the system achieved an \textbf{F1 of 29.54\%} and matched 237 of 944 reference issues.
The reports contained at least one match in \textbf{106 of 151 PRs (70.2\%)}.

\paragraph{Experimental setup.}
We assigned all 438 change groups to the Scenario Agent and verified that the General Agent received no requests.
For each scenario, the agent held the caller, input, and preconditions fixed and compared behavior across the two revisions (Section~\ref{sec:scenario-based-code-review}).
We retained evidence prefetching, up to one batch of follow-up reads per group, candidate verification, and PR-level synthesis, including additional review.
Both the reviewer and the judge used \texttt{deepseek-flash} with thinking disabled.
We processed up to 16 repositories concurrently and reviewed up to eight groups per PR in parallel.
We scored 149 complete reports and two partial reports.
In each partial report (FreeCAD PR~\#20825 and ClickHouse PR~\#80391), the reviewer lacked sufficient evidence to assess one file.

\paragraph{Group-level findings.}
The Scenario Agent proposed 478 candidate findings in 193 of the 438 groups.
FlashCodeReview located the quoted code for 476 candidates in the assigned files.
The agent requested follow-up evidence in eight groups.

\paragraph{A cache key regression.}
In \texttt{uv} PR~\#11088, the Scenario Agent proposed one finding without requesting further evidence.
The final report traced a cache collision to URL decoding.
Consider two requests to the same host with paths \texttt{/a\%2Fb} and \texttt{/a/b}.
The old code preserved the encoded slash, so the paths produced distinct cache keys.
The new code decoded the entire path before calling \texttt{set\_path}, turning both paths into \texttt{/a/b}.
The cache could therefore return the same entry for different resources.
The evaluator matched this finding to the reference issue about encoded slashes.

\begin{table}[!htbp]
  \centering
  \caption{Final reports on AACR-Bench v2 with thinking disabled. All three configurations retain PR-level synthesis. The last two rows come from separate runs in Table~\ref{tab:main-results}.}
  \label{tab:scenario-only}
  \small
  \setlength{\tabcolsep}{4pt}
  \begin{tabular*}{\linewidth}{@{\extracolsep{\fill}}lrrr@{}}
    \toprule
    Group reviewers & F1 & Precision & Recall \\
    \midrule
    Scenario Agent only & 29.54\% & 35.88\% & 25.11\% \\
    General Agent only & 33.02\% & 36.28\% & 30.30\% \\
    General Agent and Scenario Agent & 31.03\% & 31.10\% & 30.96\% \\
    \bottomrule
  \end{tabular*}
\end{table}

\paragraph{Scoring.}
Under the file-level semantic matching protocol~\citep{alibabaaacrmetrics}, 221 of 616 comments covered at least one previously unmatched reference issue.
A comment can match several issues, so these 221 comments covered 237 distinct issues.
We computed F1 for the scenario-only run from the unrounded precision ($221/616$) and recall ($237/944$).
The official evaluator reports 0.295 to three decimal places.

\paragraph{Unmatched comments and missed issues.}
Six comments repeated earlier matches, 233 did not match any reference issue in the same file, and 156 concerned files with no reference issues.
Of the 707 missed issues, 402 (56.9\%) were in files that received a comment and 305 were in files that received none.
Comment locations alone cannot establish which code the agent read.

\paragraph{Review cost.}
Mean review time was 28.93 seconds per PR (median 21.56). Mean token use was 57,872 per PR (median 39,628), including both input and output. These measurements exclude repository preparation and judging.

\paragraph{Interpretation.}
With scenario-only group review, precision was 0.40 percentage points lower and recall was 5.19 points lower than with general-only group review (Table~\ref{tab:scenario-only}).
The final reports can include issues first found during PR-level review, so these scores measure the entire configuration.
The separate paired experiment in Appendix~\ref{sec:scenario-agent-effect} holds the initial evidence fixed.
After an initial general review, two rounds of blind model judging confirmed at least one additional issue in 23 of 151 PRs for the Scenario Agent and in 6 of 151 for a second general review.

\clearpage
\begingroup
\linespread{1}\selectfont
\setlength{\intextsep}{6bp plus 1bp minus 1bp}
\setlength{\parskip}{3bp plus .5bp minus .5bp}
\titlespacing*{\subsection}{0pt}{9bp}{5bp}
\section{Scenario Agent Evaluation and Case Studies}
\label{app:case-studies}

\subsection{Effectiveness of the Scenario Agent}
\label{sec:scenario-agent-effect}

\paragraph{Review runs}
We compared two ways to find issues missed by an initial general review (G1). A second general review (G2) repeated the G1 prompt, while the Scenario Agent (S) selected and reviewed a concrete scenario.
We ran all three reviews independently on 414 groups from 151 PRs in AACR-Bench~v2~\citep{zhang2026aacrbench}. All runs used the same DeepSeek Flash model and the same initial evidence, limited to the diff and source excerpts.
For two groups with truncated responses, we repeated all three runs with the same higher output limit. This yielded 1,242 usable responses.

\paragraph{Finding validation}
For both G2 and S, we took the first one, two, or three raw comments per group, with three as the primary budget. We located the comments in the source and excluded root causes reported in any locatable G1 comment.
The same judge model used different prompts in two rounds, both blind to the review strategy. It could consult both source revisions, tests, and reference comments.
The second round revisited 89 candidates accepted in the first round and 101 marked as lacking sufficient evidence. The judge saw the G1 comments but not the first-round verdicts.
We counted each root cause once per PR and strategy, and only if both rounds confirmed the trigger, the responsible change, and the consequence.

\begin{table}[!htbp]
  \centering
  \caption{PRs with at least one new issue confirmed in both rounds of blind review on AACR-Bench v2. We compute percentage-point differences from unrounded rates.}
  \label{tab:scenario-agent-effect}
  \small
  \setlength{\tabcolsep}{3pt}
  \begin{tabular*}{\linewidth}{@{\extracolsep{\fill}}lccc@{}}
    \toprule
    Comments per group & General (G2) & Scenario (S) & S $-$ G2 (pp) \\
    \midrule
    1 & 2/151 (1.3\%) & 10/151 (6.6\%) & +5.3 \\
    2 & 5/151 (3.3\%) & 18/151 (11.9\%) & +8.6 \\
    \textbf{3 (primary)} & \textbf{6/151 (4.0\%)} & \textbf{23/151 (15.2\%)} & \textbf{+11.3} \\
    \bottomrule
  \end{tabular*}
\end{table}

\paragraph{Paired results}
S found new issues in more PRs than G2 at all three budgets (Table~\ref{tab:scenario-agent-effect}).
At three comments per group, the difference was 11.3 percentage points. A bootstrap clustered by repository gave a 95\% confidence interval of +5.4 to +17.5 points.
S alone found a new issue in 20 PRs, G2 alone in 3, both in 3, and neither in 125.

\subsection{Supplementary Results and Case Studies}
\label{app:scenario-agent-supplementary}

\begin{table}[!htbp]
  \centering
  \caption{Supplementary outcomes for the Scenario Agent experiment on AACR-Bench v2.}
  \label{tab:scenario-agent-supplementary}
  \small
  \begin{tabular*}{\linewidth}{@{\extracolsep{\fill}}lcc@{}}
    \toprule
    Outcome & G2 & S \\
    \midrule
    New root causes & 6 & 28 \\
    PRs with a verified reference issue match & 1 & 9 \\
    Groups with a new location in the first comment & 6/414 & 35/414 \\
    New root causes with a scenario explanation & 5 & 24 \\
    Mean input and output tokens per review group & 7,429 & 7,650 \\
    PRs with a new issue after removing known errors & 5/151 & 21/151 \\
    \bottomrule
  \end{tabular*}
\end{table}

In Table~\ref{tab:scenario-agent-supplementary}, a reference match requires both
rounds to identify the same benchmark issue. The location measure treats two
locations as equivalent if they are at most ten lines apart in the same file
and snapshot. A scenario explanation specifies the trigger, behavior before and
after the change, and consequence, as confirmed in the second round.
We counted input and output tokens for usable second-pass responses.
S used 3.0\% more tokens per group than G2. Manual checks of selected cases
revealed false positives. After excluding these errors, S found a new issue in
21 of 151 PRs and G2 in 5 of 151, a difference of 10.6 percentage points.

\paragraph{Source examples}
In SDL PR~\#12718, S considered successive offscreen submissions without
presentation or an explicit wait. The old \texttt{VULKAN\_Submit} checked for
completed work and attempted cleanup on every submission. The changed code does
so on the presentation branch, so completed offscreen work can accumulate until
another cleanup path runs.

In Cline PR~\#5955, S considered a command that produces normal output, followed
by a user pause of more than 30 seconds. The old code waited for input directly.
The changed code starts the
\texttt{BUFFER\_STUCK} timer before waiting for input, so a normal pause can be
classified as a stuck terminal.
\par
\endgroup

\clearpage
\begingroup
\linespread{0.92}\selectfont
\setlength{\parskip}{.5pc}
\setlength{\intextsep}{6bp plus 1bp minus 1bp}
\titlespacing*{\section}{0pt}{13bp}{7bp}
\section{Sensitivity to the Initial Evidence Budget}
\label{app:initial-evidence-budget}

We vary the initial evidence budget for \mbox{FlashCodeReview} on
SWE-PRBench~\citep{kumar2026sweprbench}, keeping grouping, the retrieval strategy,
the one-round follow-up limit, and PR-level refinement fixed.
At 2,000 tokens, F1 and recall are highest (Table~\ref{tab:initial-evidence-budget}).
The default budget of 3,500 tokens yields the highest precision and shortest
mean review time. Its F1 is 0.03 percentage points below the highest score.
At 7,000 tokens, the mean pack grows to 3,593 tokens and F1 falls to 46.24\%.

\begin{table}[!htbp]
  \centering
  \caption{Initial evidence budget on SWE-PRBench. At 3,500 tokens, the scores,
    total tokens per PR, and review time come from the FlashCodeReview row of
    Table~\ref{tab:main-results}. Mean pack sizes come from the budget experiment.
    Bold marks the highest scores and the lowest per-PR costs.}
  \label{tab:initial-evidence-budget}
  \small
  \setlength{\tabcolsep}{3pt}
  \begin{tabular*}{\linewidth}{@{\extracolsep{\fill}}ccccccc@{}}
    \toprule
    Budget (tokens) & F1 & Precision & Recall & Mean tokens/pack & Total tokens/PR & Time (s/PR) \\
    \midrule
    1,000 & 45.69\% & 52.22\% & 54.30\% & 847 & \textbf{42.5k} & 8.52 \\
    2,000 & \textbf{46.83\%} & 53.42\% & \textbf{57.97\%} & 1,672 & 44.4k & 8.63 \\
    3,500 & 46.80\% & \textbf{56.50\%} & 54.70\% & 2,688 & 46.3k & \textbf{7.83} \\
    7,000 & 46.24\% & 53.72\% & 56.06\% & 3,593 & 49.8k & 10.23 \\
    \bottomrule
  \end{tabular*}
\end{table}

\section{Sources of Efficiency Gains}
\label{app:efficiency-sources}

On SWE-PRBench~\citep{kumar2026sweprbench}, both FlashCodeReview configurations use fewer calls per PR and fewer input tokens
per call than OpenCodeReview~\citep{li2026opencodereview}
(Table~\ref{tab:input-token-decomposition}). OpenCodeReview uses $21.50$ times as many input tokens per PR as FlashCodeReview with both agents, reflecting $5.06$ times as many calls and $4.25$ times as many input
tokens per call. With the General Agent alone, the corresponding decomposition
is $34.77 \approx 7.14 \times 4.87$.

\begin{table}[!htbp]
  \centering
  \caption{Model calls and input token use per PR.}
  \label{tab:input-token-decomposition}
  \small
  \setlength{\tabcolsep}{3pt}
  \begin{tabular*}{\linewidth}{@{\extracolsep{\fill}}lccc@{}}
    \toprule
    Method & Calls/PR & Input tokens/call & Input tokens/PR \\
    \midrule
    OpenCodeReview (1.13.13) & 79.71 & 19,606 & 1,562,813 \\
    FlashCodeReview & 11.17 & 4,024  & 44,944 \\
    FlashCodeReview (w/ SA) & 15.74 & 4,617  & 72,673 \\
    \bottomrule
  \end{tabular*}
\end{table}

\hyperref[sec:scaling-pr-size]{Section~\ref*{sec:scaling-pr-size}} reports total token use and review speedup by PR size (Table~\ref{tab:cost-by-pr-size}).

\paragraph{Inference efficiency}
Agentic Soft-Token Compression~\citep{he2026astc} carries forward absorbed
context as soft tokens within long-horizon LLM agents. For rollback-capable
diffusion language models, Archer~\citep{he2026archer} reuses cached prompt
key-value states, and Rider~\citep{he2026rider} caches key-value states and
outputs at positions with stable predictions across recomputations.

\section{Do More Rounds of Follow-Up Retrieval Improve Review Quality?}
\label{sec:follow-up-effect}

We varied the follow-up limit for \mbox{FlashCodeReview} from zero to five rounds per pass on
SWE-PRBench~\citep{kumar2026sweprbench}, keeping the General Agent, change
grouping, and initial evidence fixed. Each pass could stop early.

Raising the limit from one to two rounds increased the number of retrieval
batches from 20 to 28 (Table~\ref{tab:follow-up-effect}). As the limit rose from two to five
rounds, mean token use increased from 21.9k to 22.6k per PR and F1 fell from
40.59\% to 39.14\%. These results are consistent with distraction from
irrelevant context~\citep{shi2023distracted}, though we did not measure
the relevance of later reads.

\begin{table}[!htbp]
  \centering
  \caption{SWE-PRBench results by follow-up limit. The default scores and token
    use come from the \mbox{FlashCodeReview} row of Table~\ref{tab:main-results}. The retrieval
    experiment supplies all batch counts and the other rows.}
  \label{tab:follow-up-effect}
  \small
  \setlength{\tabcolsep}{3pt}
  \begin{tabular*}{\linewidth}{@{\extracolsep{\fill}}cccccc@{}}
    \toprule
    Max. rounds & Actual batches & F1 & Precision & Recall & Mean tokens/PR \\
    \midrule
    1 (default) & 20 & 46.80\% & 56.50\% & 54.70\% & 46.3k \\
    \midrule
    0 & 0 & 39.66\% & 50.02\% & 43.03\% & 18.8k \\
    2 & 28 & 40.59\% & 50.27\% & 45.28\% & 21.9k \\
    3 & 31 & 40.17\% & 49.79\% & 45.35\% & 22.1k \\
    4 & 35 & 39.21\% & 50.46\% & 43.83\% & 22.3k \\
    5 & 35 & 39.14\% & 50.02\% & 42.83\% & 22.6k \\
    \bottomrule
  \end{tabular*}
\end{table}

\par
\endgroup
\clearpage
\section{Which Review Stage First Finds Each Reference Issue in the Final Report?}
\label{sec:final-match-stages}

In the SWE-PRBench traces for \mbox{FlashCodeReview}, we count each reference comment matched in the final report once, at the first stage that identified the issue.
The initial review accounts for 90.8\% of these matches. Follow-up retrieval and additional review together account for the remaining 9.2\%.

From initial review to final output (Table~\ref{tab:final-match-stages}), precision rises by 11.12 percentage points and F1 by 6.59 points. Recall rises by 0.09 points, from 62.11\% to 62.20\%.

\begin{table}[!htbp]
  \centering
  \caption{Mean per-PR scores by comment pool on SWE-PRBench. Final output scores come from Table~\ref{tab:main-results}.}
  \label{tab:final-match-stages}
  \small
  \setlength{\tabcolsep}{3pt}
  \begin{tabular*}{\linewidth}{@{\extracolsep{\fill}}lccc@{}}
    \toprule
    Comment pool & F1 & Precision & Recall \\
    \midrule
    Initial review & 41.61\% & 41.68\% & 62.11\% \\
    Follow-up retrieval & 10.60\% & 11.93\% & 11.97\% \\
    Additional review & 34.56\% & 39.27\% & 39.41\% \\
    Final output & \textbf{48.20\%} & \textbf{52.80\%} & \textbf{62.20\%} \\
    \bottomrule
  \end{tabular*}
\end{table}

\section{How Does Removing Each Component Affect Review Quality and Cost?}
\label{app:component-ablations}
\label{app:component-removal}

Table~\ref{tab:component-ablations} adds grouping and initial evidence ablations to the \mbox{SWE-PRBench}~\citep{kumar2026sweprbench} results in Table~\ref{tab:main-ablations}.
The w/o Scenario Agent row matches FlashCodeReview in Table~\ref{tab:main-results}.
Removing refinement, additional review, or grouping lowers F1 by 6.20, 5.80, and 4.50 percentage points, respectively. Only these three differences have 95\% intervals entirely below zero.

\begin{table}[!htbp]
  \centering
  \caption{Component ablations on SWE-PRBench. $\Delta$F1 is the change in percentage points from the first row (48.20\%), with 95\% intervals in brackets. Time and token use are per-PR means.}
  \label{tab:component-ablations}
  \small
  \setlength{\tabcolsep}{3pt}
  \begin{tabular*}{\linewidth}{@{\extracolsep{\fill}}lcccccc@{}}
    \toprule
    Method & F1 & Precision & Recall & $\Delta$F1 (pp) [95\% interval] & Time (s/PR) & Tokens/PR \\
    \midrule
    FlashCodeReview (w/ SA) & 48.20\% & 52.80\% & 62.20\% & \textemdash & 8.84 & 75.2k \\
    w/o Grouping & 43.70\% & 50.30\% & 53.80\% & $-4.50$ [$-8.42$, $-0.82$] & 8.32 & 107.3k \\
    w/o Local Evidence & 46.20\% & 51.70\% & 58.70\% & $-2.00$ [$-6.16$, $+2.19$] & 9.03 & 72.6k \\
    w/o Symbol Evidence & 48.20\% & 53.30\% & 60.30\% & $0.00$ [$-3.92$, $+4.91$] & 9.86 & 68.5k \\
    w/o Prefetch & 46.30\% & 50.30\% & 60.20\% & $-1.90$ [$-5.91$, $+2.85$] & 9.33 & 63.1k \\
    w/o Follow-Up & 46.70\% & 51.00\% & 59.20\% & $-1.50$ [$-6.35$, $+2.54$] & 8.69 & 68.9k \\
    w/o Scenario Agent & 46.80\% & 56.50\% & 54.70\% & $-1.40$ [$-6.16$, $+3.29$] & 7.83 & 46.3k \\
    w/o Additional Review & 42.40\% & 52.20\% & 49.80\% & $-5.80$ [$-10.67$, $-1.60$] & 6.25 & 57.3k \\
    w/o Refinement & 42.00\% & 43.10\% & 62.40\% & $-6.20$ [$-10.76$, $-2.11$] & 3.92 & 44.2k \\
    \bottomrule
  \end{tabular*}
\end{table}

\clearpage
\begingroup
\setlength{\rightskip}{0pt plus 0.6em}
\section{How Does FlashCodeReview Compare with the Latest Version of OpenCodeReview?}
\label{app:thinking-enabled}

On AACR-Bench v2~\citep{zhang2026aacrbench}, we compare OpenCodeReview
v1.14.14~\citep{li2026opencodereview} and both FlashCodeReview configurations
on the same 151 PRs and 944 reference issues. All three enable thinking
for primary review. Table~\ref{tab:main-results} reports the separate
comparison with OpenCodeReview v1.13.13 and thinking disabled.

\begin{table}[!htbp]
  \centering
  \caption{AACR-Bench v2 results at high reasoning effort. Precision, recall,
    and F1 are percentages. Token counts are means per PR, and k denotes thousands.
    Bold marks the best value in each column.}
  \label{tab:thinking-results}
  \small
  \setlength{\tabcolsep}{3pt}
  \begin{tabular*}{\linewidth}{@{\extracolsep{\fill}}lcccc@{}}
    \toprule
    Method & Precision \(\uparrow\) & Recall \(\uparrow\) & F1 \(\uparrow\) & Tokens/PR \(\downarrow\) \\
    \midrule
    OpenCodeReview v1.14.14 & 24.34 & \textbf{35.06} & \textbf{28.74} & 2,931.0k \\
    FlashCodeReview & \textbf{31.65} & 24.05 & 27.33 & \textbf{120.8k} \\
    FlashCodeReview (w/ SA) & 28.46 & 25.11 & 26.68 & 243.4k \\
    \bottomrule
  \end{tabular*}
\end{table}

\paragraph{Results}
OpenCodeReview achieves the highest recall (35.06\%) and F1 (28.74\%) in
Table~\ref{tab:thinking-results}. \mbox{FlashCodeReview} leads
in precision at 31.65\%. Relative to OpenCodeReview, its precision is
7.31 percentage points higher and its F1 is 1.41 points lower. Compared with OpenCodeReview, FlashCodeReview uses 95.88\% fewer tokens per PR with the General Agent alone and 91.70\% fewer with both agents.

The two FlashCodeReview configurations have 167 matched reference issues in common.
Of the remaining matches, 70 are unique to the two-agent configuration and 60 to the General Agent alone. The corresponding totals are 237 and 227 issues, a difference of 10. Recall rises by 1.06 percentage points and precision falls by
3.19 points. The General Agent ran independently in each configuration,
so these differences cannot be attributed solely to the Scenario Agent.

\paragraph{Experimental setup}
All systems use the official DeepSeek Flash API with the same primary
review budget and concurrency limits (Table~\ref{tab:thinking-settings}).
We run FlashCodeReview with the General Agent alone and with both agents. The Scenario Agent compares behavior before and after the change under the same scenario. For auxiliary tasks such as file grouping, comment
filtering, and report consolidation, OpenCodeReview keeps thinking enabled
and both FlashCodeReview configurations disable it.

\begin{table}[!htbp]
  \centering
  \caption{Review and judge settings. The output limit is per primary review
    request. Concurrency limits apply across PRs and to model calls within each PR.}
  \label{tab:thinking-settings}
  \small
  \renewcommand{\arraystretch}{1.05}
  \setlength{\tabcolsep}{3pt}
  \begin{tabular*}{\linewidth}{@{\extracolsep{\fill}}lccc@{}}
    \toprule
    Setting & OpenCodeReview v1.14.14 & FlashCodeReview & FlashCodeReview (w/ SA) \\
    \midrule
    Review model & DeepSeek Flash & DeepSeek Flash & DeepSeek Flash \\
    Reasoning effort & High & High & High \\
    Output limit (tokens) & 65,536 & 65,536 & 65,536 \\
    Thinking on auxiliary tasks & On & Off & Off \\
    Concurrent PRs & 48 & 48 & 48 \\
    Concurrent calls per PR & 8 & 8 & 8 \\
    Scenario Agent & --- & Off & On \\
    \midrule
    Semantic judge & DeepSeek Flash & DeepSeek Flash & DeepSeek Flash \\
    Judge thinking & Off & Off & Off \\
    Judge temperature & 0 & 0 & 0 \\
    \bottomrule
  \end{tabular*}
\end{table}

\paragraph{Evaluation}
We use the official AACR-Bench scoring protocol~\citep{alibabaaacrmetrics}
and score all submitted comments, including those on the pre-change revision.
We retain partial reports and PRs without comments. Precision is the share
of comments that cover a previously unmatched issue. Recall is the share of
distinct reference issues covered. We pool counts across PRs and compute F1
from unrounded precision and recall.

We count cached input and reasoning output tokens once each and exclude judge calls. Eight of 1,951 requests for FlashCodeReview lacked usage
records. We did not estimate the missing usage, so the reported savings may be overstated.

\par
\endgroup
\clearpage
\begingroup
\linespread{1}\selectfont
\setlength{\parskip}{2.5bp plus 0.4bp minus 0.4bp}
\section{Baseline Configurations and Evaluation Protocols}
\label{app:baseline-reproduction}

\subsection{AACR-Bench v2 Evaluation}
\label{app:aacr-evaluation}

\paragraph{Shared setup}
AACR-Bench v2~\citep{zhang2026aacrbench} at revision \commit{c99d126f17ad}
contains 151 PRs and 944 reference comments~\citep{alibabaaacrdata}.
Reviewers see the frozen snapshots and commit ranges. Only the
evaluator~\citep{alibabaaacrmetrics} sees the references.
For Table~\ref{tab:main-results}, the adapters and judge use DeepSeek-V4.1-Flash~\citep{deepseek2026v41flash}
(\texttt{deepseek-flash}) with thinking disabled.
The replay uses the pinned binaries and container images in the baseline archive.
The runner selects a CLI via \path{--method}.

\paragraph{Scoring}
Precision is the fraction of findings that match at least one previously
uncovered reference in the same file. Recall is the fraction of distinct
reference comments covered. For AACR-Bench v2 in Table~\ref{tab:main-results} and the corresponding
DeepSeek rows in Table~\ref{tab:model-comparison}, we compute F1 as
$2PR/(P+R)$ from the displayed precision $P$ and recall $R$.

\paragraph{Claude Code}
We use Claude Code 2.1.169~\citep{anthropicclaudecode}. The AACR wrapper invokes the Code Review plugin~\citep{anthropicplugin} with \texttt{/code-review} on the \path{base...head} commit range. The adapter routes the main agent and review subagents through the Anthropic-compatible gateway. The wrapper compares findings reported incrementally via MCP with those parsed from the JSON output. It selects the larger set and prefers MCP on ties.

\paragraph{Codex}
We use Codex CLI 0.140.0~\citep{openaicodex} and invoke its native review mode through \texttt{codex exec review}. The adapter sets the review model to
\texttt{deepseek-flash}. The Responses gateway requests reasoning effort
\texttt{none} and explicitly disables thinking upstream. The AACR wrapper
captures findings through MCP and parses the JSONL event stream as a second
source, using the same selection rule as for Claude Code.

\paragraph{GitHub Copilot CLI}
We use GitHub Copilot CLI 1.0.123 for Linux x64~\citep{githubcopilotcli}. A terminal driver submits \texttt{/review} for the frozen commit range and checks the event stream for
dispatch to the native code-review subagent and evidence that it inspected the
target diff. The adapter uses the DeepSeek gateway with reasoning effort
\texttt{none} and extracts findings from the review report, preserving their
file and line references.

\paragraph{OpenCodeReview}
We run OpenCodeReview v1.13.13~\citep{li2026opencodereview} at revision
\commit{445ad9dea305}. The \path{run_ocr.py} replay
runner invokes the native \texttt{review} command with 10 PR workers, one
attempt per PR, and up to eight concurrent groups. The requested tool limit
of 30 is raised to the native minimum of 50. The gateway uses the Chat
Completions API with thinking disabled.

\paragraph{Timing and usage}
The CLI and OpenCodeReview replay runners impose a 1,860-second review
deadline. Review time excludes repository preparation and scoring.
Token totals include recorded inputs (including cached tokens) and outputs. The separate archive in Figure~\ref{fig:review-efficiency}(a--c) uses
four PR workers per method. FlashCodeReview and OpenCodeReview allow six
and eight concurrent groups, respectively, with process timeouts of 2,100
and 1,800 seconds. The token curve omits unrecorded usage for 12 OpenCodeReview
requests across seven PRs.

\subsection{LegoReview-Bench Evaluation}
\label{app:legoreview-evaluation}

LegoReview-Bench~\citep{wang2026legoreview} covers 75 PRs from 46 repositories
in eight languages. The 64 defect PRs contain 430 reference issues.
A finding matches an issue if both identify the same underlying problem.
For each defect PR, $TP$ and $FN$ count covered and missed reference
issues, respectively, and $FP$ counts unmatched findings. A single finding
can cover several issues. We compute $P=TP/(TP+FP)$, $R=TP/(TP+FN)$,
and $\mathrm{F1}=2TP/(2TP+FP+FN)$, setting $P=0$ if no findings are reported.
On the 11 clean PRs, every valid report receives $R=1$. Precision and F1
are both 1 if the report contains no findings and 0 otherwise. We average each metric over all 75 PRs
with equal weight per PR.

For the three CLI runs, DeepSeek-V4.1-Flash performs review and matching.
The earlier OpenCodeReview and FlashCodeReview runs use the same averaging
rules. Costs reflect each batch's environment. CLI costs include same-session
continuations and exclude scoring. The Codex mean of 820.0k tokens per PR
uses recorded usage only. One request for BCR-5372 lacks a usage record.
\par
\endgroup

\filbreak
\section{FlashCodeReview Implementation and Configuration}
\label{app:method-configuration}

Table~\ref{tab:method-configuration} lists the default settings for FlashCodeReview.
Section~\ref{sec:main-results} describes the evaluation runs, and
Appendix~\ref{app:baseline-reproduction} details the baseline configurations.

\begin{table}[!htbp]
  \centering
  \caption{Default settings of the FlashCodeReview reference implementation.}
  \label{tab:method-configuration}
  \small
  \renewcommand{\arraystretch}{1.10}
  \begin{tabular*}{\linewidth}{@{\extracolsep{\fill}}lp{0.66\linewidth}@{}}
    \toprule
    Component & Default setting \\
    \midrule
    Review profiles & \texttt{multi} runs the General Agent and Scenario Agent. \texttt{single} runs the General Agent only. Both use PR-level synthesis. \\
    File grouping & A two- or three-file change is grouped directly if it has fewer than 200 added and deleted lines in total. Larger sets use model-based grouping, followed by a limit of 10 files per group and a check against the diff budget. \\
    Model budgets & 200,000 context tokens. The estimated prompt limit is 80\% of that window. The maximum completion is 16,384 tokens. \\
    Initial evidence & Up to 3,500 tokens per pass, capped at two-thirds of the space left after the instructions, group prompt, and a 400-token allowance. Up to six ranked symbols are searched. \\
    Local source windows & For a PR-head hunk starting at line $s$ with $n$ lines in a file of $L$ lines, the inclusive window is $[\max(1,s-6),\min(L,s+\min(n,30)+6)]$. Line numbers start at 1. A Python window may expand to include the enclosing function. \\
    Symbol evidence & The resolver selects at most one definition, one other use, and one test match per symbol. Each match uses up to five preceding and 24 following lines. \\
    Follow-up retrieval & Each pass allows one batch of up to six requests. Unused initial evidence tokens carry over. The batch can add up to 2,000 tokens to this balance, subject to the remaining prompt space. A line-based request uses up to 12 preceding and 24 following lines. \\
    Additional review & The gap review inspects up to 18 completed files and passes up to three hunks to one request. The context review considers up to 24 files and selects up to eight regions, with at most two per file. \\
    Scheduling & Up to eight concurrent review passes and 16 concurrent Git operations. The dispatcher prioritizes groups with larger diffs when using parallel workers. \\
    Decoding and timeouts & The CLI model alias defaults to \texttt{deepseek-flash}, with temperature 0 and thinking disabled. The CLI allows five minutes per model request and 30 minutes per review. \\
    \bottomrule
  \end{tabular*}
\end{table}

\paragraph{Window boundaries}
A ten-line hunk starting at line 100 spans lines 100--109.
The initial window spans lines 94--116, with six preceding and seven
following lines, before clipping to the file or extending to a Python function.

\paragraph{Sensitivity experiments}
Both profiles share the same default limits. The budget experiment in
Table~\ref{tab:initial-evidence-budget} requires replacing the 3,500-token cap
with each listed budget while retaining the prompt-space constraint. The follow-up experiment
(Appendix~\ref{sec:follow-up-effect}) varies the maximum number of batches.
The reference CLI fixes this limit at one. Testing zero requires skipping
follow-up reads. Testing higher limits requires allowing the reviewer to
request another batch after inspecting the preceding results.

\paragraph{Evidence handling}
The initial evidence cache is keyed by group and budget. Each pass starts from
its own copy of the cached source windows. Follow-up retrieval removes duplicate
requests, executes the remaining requests as parallel Git reads, and integrates the resulting source windows in
request order. The engine matches quoted source against the diff before
searching the full head file for an anchor. PR-level synthesis reuses the
engine's Git and model interfaces and produces the same report format for both
review profiles.

\clearpage
\begingroup
\linespread{1}\selectfont
\setlength{\parskip}{3bp plus .4bp minus .4bp}
\setlength{\intextsep}{8bp}
\titlespacing*{\subsection}{0pt}{10bp}{5bp}
\titlespacing*{\paragraph}{0pt}{5bp}{.5em}
\section{System Graph Construction and Evidence Coverage}
\label{app:system-graph-annotation}

For Figure~\ref{fig:evidence-coverage}(b), we use 944 reference comments to construct one System Graph for each of the 151 PRs in AACR-Bench v2~\citep{zhang2026aacrbench}.
In this retrospective analysis, the annotation scripts assign lines to the three layers without reading either system's review traces. We freeze the graphs before replaying both systems' inputs against the same reference lines.

\subsection{Constructing a Line-Level System Graph}
\label{app:graph-construction}

\paragraph{Aligning source lines across revisions.}
For each comment, we separate the claim from the suggested fix and identify the trigger and the cited lines.
A node is a nonblank line identified by PR, revision, repository-relative path, and line number.
We check source text against the Git merge base and PR head listed in the manifest.
Using diff hunks and rename records, we map unchanged lines to the head and keep deleted lines at the merge base.
We count the old and new lines of a replacement separately.
For two comments citing blank lines, we locate the operation described in the comment and preserve the original coordinates for auditing.

\paragraph{Static analysis.}
We use Universal Ctags 6.2.1 to index declarations and Tree-sitter to parse source files into syntax trees.
Starting at the cited statements, we construct a bounded static slice of candidate dependencies.
For calls, we match the callee name against the index, rank matches by file location, receiver, and imports, and leave ties unresolved.
For definition--use links, we look for a variable's nearest preceding binding in the same lexical scope.
For control dependencies, we walk up the syntax tree to find the conditions governing execution of the statement.

\paragraph{Checking evidence paths.}
An evidence path is a set of source blocks that jointly support or refute a claim under a given trigger.
We use identifiers in the comment and diff to retrieve numbered excerpts of definitions, callers, and tests. We collect paths from the original model annotations and a second set of proposals.
The first pass used \texttt{deepseek-flash} with temperature 0, thinking disabled, JSON output, and up to 6,000 output tokens per batch of at most three comments from one PR.
A separate model pass judges whether the source supports the claim, refutes it, or leaves it unresolved. We withhold earlier judgments, block roles, and review traces.
We try removing all blocks from one file or a single block. If the verdict stays the same, we discard the blocks and repeat until no further deletion preserves it.
We reuse 1,924 archived path checks and 4,960 deletion tests. Structural rules decided 2,782 tests, for example when a deletion removed the cited location.

\paragraph{Selecting core evidence.}
We retain supporting paths for 412 comments and candidate counterevidence for 89.
For these 501 comments, we keep the lines common to all retained paths for each claim. A single path contributes all its lines.
For the remaining 443 comments, we compare the original annotation, the second proposal, and the static slice. Lines selected by at least two sources become provisional core candidates.
These sources may overlap. Testing whole blocks cannot establish that each line is individually necessary.

\paragraph{Bounding auxiliary context.}
We include static dependencies one hop from a cited line or core candidate.
Tree-sitter also supplies the nearest enclosing statement, up to two enclosing conditions, and the function signature. We skip syntax spans over 12 lines and keep verified lines if parsing fails.
The benchmark label limits automatic expansion to the diff with three lines of context on either side, the same file, or the broader project. Explicit evidence paths may cross these boundaries.

\paragraph{Merging annotations.}
We assign each line its highest-priority role across all comments on the PR (Table~\ref{tab:system-graph-annotation}).
We record each dependency's source, type, and two sets of endpoint lines.
We retain both sets intact if they are distinct and all their lines are in the graph. We exclude links based solely on syntactic containment.
Across 151 PRs we obtain 15,862 lines and 7,047 candidate relations.

\begin{table}[!htbp]
  \centering
  \caption{Line assignment in Figure~\ref{fig:evidence-coverage}(b). A line belongs to one layer per PR, based on its role in verifying a claim.}
  \label{tab:system-graph-annotation}
  \small
  \renewcommand{\arraystretch}{1.10}
  \begin{tabular*}{\linewidth}{@{\extracolsep{\fill}}l p{0.62\linewidth} r@{}}
    \toprule
    Role & Assignment rule, in priority order & Lines \\
    \midrule
    Direct Review & Lines cited by a reference comment and core candidates added or deleted by the PR. & 5,379 \\
    Core Dependencies & Core candidates outside Direct Review. & 2,451 \\
    Auxiliary Context & Other evidence blocks, alternative paths, adjacent dependencies, and enclosing syntax. & 8,032 \\
    \bottomrule
  \end{tabular*}
\end{table}
\clearpage
\subsection{Measuring Evidence Coverage from Review Traces}
\label{app:graph-coverage}

\paragraph{From a call site to a core dependency.}
In GoFr PR~\#1395, the reference comment asks whether another process can take a port before the test server starts.
At revision \texttt{2c0c0997}, lines 43--45 of \texttt{pkg/gofr/testutil/port.go} call \texttt{GetFreePort} three times.
These three lines fall under Direct Review.
Both retained paths include lines 16, 17, 19, 21, 22, and 24 in the function body.
Line 21 closes the listener before line 24 returns the port number, so the caller receives a port number with no reservation.
One annotated call relation links the three call sites to the six core dependency lines.
The signature on line 13 and the environment variable assignments on lines 47--49 provide Auxiliary Context.
Both systems initially received all three calls.
Of the six core dependency lines, OpenCodeReview initially received only line 24, while FlashCodeReview received all six.

\paragraph{Replaying model inputs.}
For each PR $p$ and system $s$, let $I_{p,s}$ be the union of source lines in the first review request for each change group and agent.
For OpenCodeReview, we use the patch and context in each group's first main request. For FlashCodeReview, we use the initial evidence in each agent's first request.
Let $U_{p,s}$ be the union of all source lines recoverable from the recorded requests, including the initial requests.
We align these lines to the Git coordinates of the reference graph.
A line seen in several groups or rounds counts once. A separate check for coverage of a relation or path requires all its lines in a single request assigned to the relevant file.

\paragraph{Computing the four quantities in Figure~\ref{fig:evidence-coverage}(b).}
Let $G_{p,r}$ be the lines assigned to role $r$ in Table~\ref{tab:system-graph-annotation}, and let $G_p$ be the union of all three roles.
For each role we divide the number of initially visible lines by the number of annotated lines, pooling counts across PRs.
The fourth quantity counts distinct lines outside the graph over the full review. In Table~\ref{tab:graph-input-counts}, lines first seen later are those in $U_{p,s}\setminus(I_{p,s}\cup G_p)$.
\[
\operatorname{InitialCoverage}_{s,r} =
\frac{\sum_p |I_{p,s}\cap G_{p,r}|}{\sum_p |G_{p,r}|},
\qquad
\operatorname{OutOfGraph}_{s} = \sum_p |U_{p,s}\setminus G_p|.
\]

\begin{table}[!htbp]
  \centering
  \caption{Counts underlying Figure~\ref{fig:evidence-coverage}(b). Percentages use the role totals in Table~\ref{tab:system-graph-annotation}. The last three rows count distinct out-of-graph lines.}
  \label{tab:graph-input-counts}
  \small
  \renewcommand{\arraystretch}{1.12}
  \begin{tabular*}{\linewidth}{@{\extracolsep{\fill}}lrr@{}}
    \toprule
    Evidence in the model input & OpenCodeReview & FlashCodeReview \\
    \midrule
    Direct Review, initial & 5,158 (95.89\%) & 5,231 (97.25\%) \\
    Core Dependencies, initial & 921 (37.58\%) & 1,374 (56.06\%) \\
    Auxiliary Context, initial & 3,801 (47.32\%) & 4,904 (61.06\%) \\
    \midrule
    Out-of-graph lines, initial & 42,330 & 87,220 \\
    Out-of-graph lines, first seen later & 226,060 & 15,020 \\
    Out-of-graph lines, cumulative & 268,390 & 102,240 \\
    \bottomrule
  \end{tabular*}
\end{table}

\paragraph{Interpreting the comparison.}
FlashCodeReview initially covered 453 additional core dependency lines. Dividing $1{,}374-921$ by $2{,}451$ gives a gain of 18.48 percentage points. We round only after computing each difference.
OpenCodeReview later received 418 of those 453 lines. By the last recorded request, OpenCodeReview had seen 2,134 core dependency lines and FlashCodeReview had seen 1,438.
FlashCodeReview initially received more out-of-graph lines, but only 15,020 additional lines appeared later, compared with 226,060 for OpenCodeReview (Table~\ref{tab:graph-input-counts}).
This gives a relative reduction of $1-102{,}240/268{,}390\approx 61.91\%$ over the full review.

\paragraph{Reproducibility checks.}
We store the line assignments, dependency endpoints, and per-comment paths separately from the recorded input coordinates.
Python scripts check the source coordinates against Git and verify the frozen files against their recorded SHA-256 digests before replay.
This lets us recompute Table~\ref{tab:graph-input-counts} from the archived graphs and input coordinates without running either reviewer again.

\paragraph{Scope of the comparison.}
Of the 151 OpenCodeReview runs, 56 completed, 94 were partial, and one failed. Of the 151 FlashCodeReview runs, 147 completed and four were partial.
We count only recorded inputs, so cumulative totals reflect how far each review progressed.
Coverage measures which lines entered the model input. It does not establish that the model used them or identified the issue.
Out-of-graph lines can help rule out false positives or assess other issues.
\par
\endgroup

\end{document}